\documentclass[a4paper,fleqn,numbers]{cas-dc}

\usepackage[numbers]{natbib}

\usepackage{amsmath}
\usepackage{amssymb}
\usepackage{booktabs}
\usepackage{threeparttable}
\usepackage{algorithm}
\usepackage{algpseudocode}
\usepackage{stfloats}
\usepackage{cuted}
\usepackage{capt-of}
\usepackage{colortbl}
\usepackage{makecell}
\usepackage{arydshln}
\usepackage{placeins}
\usepackage{times}
\makeatletter
\let\oldALG@doentity\ALG@doentity
\def\ALG@doentity{%
  \oldALG@doentity
  \hangindent=\ALG@tlm \hangafter=1%
}
\makeatother

\ExplSyntaxOn
\AtBeginDocument{
  \cs_gset:Npn \__make_fig_caption:nn #1#2
  {
    \l_fig_align_tl
    \skip_vertical:N \l_fig_abovecap_skip
    \setbox\cascaptionbox=\hbox{%
       \rmfamily\normalsize\color{scolor}#1:~#2}
    \ifdim\the\wd\cascaptionbox<\dim_use:N \l_fig_width_dim\relax
    \parbox{ \l_fig_width_dim }
         {\unskip\ignorespaces\hfil\rmfamily\normalsize
         \color{scolor}#1:~#2\hfil\par }
    \else
    \parbox{ \l_fig_width_dim }
         {\rightskip=0pt\unskip\ignorespaces\rmfamily
         \normalsize\color{scolor}#1:~#2\par }
    \fi
    \skip_vertical:N \l_fig_belowcap_skip
  }
  \cs_gset:Npn \__make_tbl_caption:nn #1#2
  {
    \l_tbl_align_tl
    \skip_vertical:N \l_tbl_abovecap_skip
    {\parbox{ \dimexpr(\l_tbl_width_dim)}
      {\rightskip=0pt\rmfamily\normalsize\color{scolor}#1\par#2\par\vskip4pt }}
    \skip_vertical:N \l_tbl_belowcap_skip
  }
  \stmausetup { size = \fontsize{11}{13}\selectfont }
  \RenewDocumentEnvironment { Abstract } { o }
  {
    \group_begin:
    \IfNoValueTF { #1 } { }
    { \tex_gdef:D \abstractname { #1 } }
    \parindent \c_zero_dim
    \box_if_empty:NTF \g_stm_key_box
    { \leftskip = .35 \textwidth }
    {
      \dim_gset:Nn \l_tmpa_dim { \box_ht:N \g_stm_key_box }
      \dim_gadd:Nn \l_tmpa_dim { \box_dp:N \g_stm_key_box }
      \leftskip .35\textwidth
      \hspace*{-.35 \textwidth }
      \noindent\hbox_to_wd:nn { \c_zero_dim } { \box \g_stm_key_box }
      \skip_vertical:n { - \l_tmpa_dim }
    }
    \noindent \abstractname \par
    \skip_vertical:n { -4pt}
    \noindent \rule{.65\textwidth}{.2pt}\par \fontsize{9}{11}\selectfont
    \ignorespaces \everypar { \parindent=1.5em }
  }
  { \par \group_end: }
}
\ExplSyntaxOff

\begin{document}
\makeatletter
\ExplSyntaxOn
\cs_gset:Npn \__cas_head:
  {
    \parbox{\textwidth}
      {
        \rmfamily\small\centering
        \__short_title:
      }
  }
\ExplSyntaxOff
\ps@cas
\makeatother

\makeatletter
\def\sectionfont{\rmfamily\normalsize\scshape\selectfont}
\renewcommand\section{\@startsection{section}{1}{\z@}%
    {10pt \@plus 3\p@ \@minus 3\p@}%
    {4\p@}%
    {\rmfamily\normalsize\scshape\selectfont\raggedright}}
\def\ssectionfont{\rmfamily\normalsize\itshape\selectfont}
\renewcommand\subsection{\@startsection{subsection}{2}{\z@}%
    {10pt \@plus 3\p@ \@minus 2\p@}%
    {.1\p@}%
    {\ssectionfont\raggedright}}
\def\sssectionfont{\rmfamily\small\itshape\selectfont}
\renewcommand\subsubsection{\@startsection{subsubsection}{3}{\z@}%
    {10pt \@plus 1\p@ \@minus .3\p@}%
    {.1\p@}%
    {\sssectionfont\raggedright}}
\makeatother
\let\WriteBookmarks\relax
\let\printorcid\relax

\setcounter{topnumber}{3}
\setcounter{bottomnumber}{2}
\setcounter{totalnumber}{5}
\setcounter{dbltopnumber}{2}
\renewcommand{\topfraction}{0.9}
\renewcommand{\bottomfraction}{0.8}
\renewcommand{\textfraction}{0.08}
\renewcommand{\floatpagefraction}{0.85}
\renewcommand{\dbltopfraction}{0.9}
\renewcommand{\dblfloatpagefraction}{0.9}

\shorttitle{AlignDet: Adaptive Geometric Alignment for High-IoU Object Detection}

\shortauthors{Yang et~al.}

\title [mode = title, size = \fontsize{24}{29}\selectfont]{AlignDet: Adaptive Geometric Alignment for High-IoU Object Detection}

\author [1,2]{Yihao Yang}[type=author,
                        role=Researcher,
                        auid=001]
\credit{Writing -- original draft, Software, Methodology, Formal analysis, Data curation, Conceptualization}

\author [1,2]{Shuxiao Li}[type=author,
                        role=Researcher,
                        auid=002]
\cormark[1]
\credit{Writing -- review \& editing, Supervision, Funding acquisition}

\affiliation [1]{organization={Institute of Automation, Chinese Academy of Sciences},
    city={Beijing},
    postcode={100190},
    country={China}}

\affiliation [2]{organization={School of Artificial Intelligence, University of Chinese Academy of Sciences},
    city={Beijing},
    postcode={100049},
    country={China}}

\cortext[cor1]{Corresponding author at: Institute of Automation, Chinese Academy of Sciences, Beijing 100190, China.\newline E-mail address: shuxiao.li@ia.ac.cn (S. Li).}


\begin{abstract}
High-precision object localization remains challenging for two-stage 
detectors: on MS COCO, our 12-epoch Cascade R-CNN baseline reaches 57.0\% 
$\text{AP}_{50}$ but only 41.4\% $\text{AP}_{75}$, where AP is average precision 
and the subscript is the intersection-over-union (IoU) threshold, reflecting a 
persistent gap under strict localization criteria. We attribute this bottleneck 
to two structural limitations: (i) cross-scale feature misalignment in the 
detection neck, where element-wise fusion cannot reconcile mismatched semantic 
abstraction and spatial localization demands across object scales; and (ii) 
scale-insensitive cascade heads that apply a single regression pathway to all 
proposals regardless of scale or geometry.

To address these limitations, we propose AlignDet, a two-stage detector that 
couples an attention-enhanced feature pyramid with a scale-adaptive cascade 
head. An adaptive parallel attention network (APAN) integrates parallel 
channel--spatial attention to recalibrate cross-scale feature fusion, enhancing 
spatial localization fidelity while preserving semantic richness. A cascade 
experts refinement head (CERHead) replaces the final-stage regressor with a 
dynamic mixture-of-experts module, in which a lightweight gating network routes 
each proposal to a specialized expert branch for scale-adaptive bounding-box 
refinement, and a mean-probability load-balancing loss prevents expert 
collapse during training.

Experiments on MS COCO, PASCAL VOC, and DIOR show that AlignDet consistently 
improves detection accuracy under the 12-epoch (1$\times$) training schedule: on 
COCO val2017, it achieves 43.6\% AP and 48.1\% $\text{AP}_{75}$, outperforming 
our 12-epoch Cascade R-CNN baseline (38.2\% AP and 41.4\% $\text{AP}_{75}$) by 
$+5.4$ AP and $+6.7$ $\text{AP}_{75}$, respectively, with a $+11.3$ large-object 
AP ($\text{AP}_L$) gain; it also improves PASCAL VOC mean average precision 
(mAP) from 77.5\% to 80.5\% and DIOR $\text{AP}_{50}$ from 77.8\% to 82.3\%. 
Ablations, including a capacity-matched control, and scale-wise error analysis 
indicate that these gains stem from scale-adaptive feature alignment and 
localization refinement rather than increased model capacity alone.
\end{abstract}


\maketitle

\section{Introduction}
\label{sec:introduction}

Two-stage object detectors remain the dominant framework for high-precision detection, yet their localization accuracy deteriorates sharply as the IoU criterion for a true positive becomes stricter \cite{zou2023object}. Representative two-stage detectors such as Faster R-CNN \cite{ren2015faster} and Cascade R-CNN \cite{cai2018cascade} attain strong performance by splitting the detection pipeline into proposal generation and subsequent region refinement modules. This capability relies on a two-component structural design: a feature pyramid neck that fuses multi-scale representations for objects of diverse spatial sizes \cite{lin2017feature}, and a cascaded detection head that iteratively refines classification confidence and bounding box coordinates.

\begin{figure}[pos=!t]
  \centering
  \includegraphics[width=1.0\linewidth]{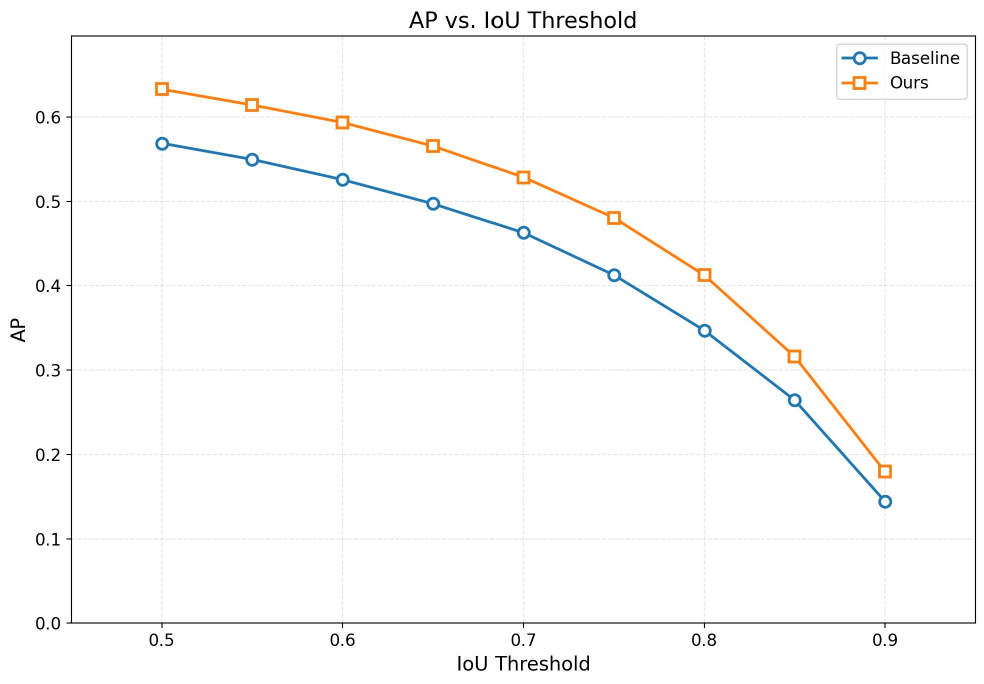}
  \caption{Comparison of AP performance under varying IoU thresholds on MS COCO val2017. The gap between AlignDet and the Cascade R-CNN baseline widens as the IoU criterion becomes stricter, confirming that the proposed method targets the high-precision localization bottleneck.}
  \label{fig:iou-gap}
\end{figure}

Despite continuous architectural improvements, the localization quality of two-stage detectors under strict evaluation criteria remains a persistent challenge. On the MS COCO benchmark, the gap between AP$_{50}$ (IoU $\geq 0.50$) and AP$_{75}$ (IoU $\geq 0.75$) is often pronounced: a 12-epoch Cascade R-CNN with a ResNet-50 backbone reaches 57.0\% AP$_{50}$ but only 41.4\% AP$_{75}$, indicating that current detectors are proficient at recognizing the presence of objects but less capable of estimating their precise spatial boundaries.
Figure~\ref{fig:iou-gap} further compares AP across IoU thresholds: the margin between our AlignDet and the Cascade R-CNN baseline is moderate at IoU $= 0.50$ but widens as the threshold increases, confirming that the bottleneck lies in precise localization rather than coarse detection. In high-precision application domains such as remote-sensing imagery, where accurate bounding boxes are essential for downstream geometric analysis, this limitation becomes particularly critical.

Recent efforts have advanced two-stage detectors along two largely separate lines. On the neck side, multi-scale enhancement (e.g., MRMNet~\cite{dong2024mrmnet}) and established attention modules~\cite{se2018,cbam2018,coordinate2021,ema2023} refine multi-scale features, yet the resulting representations are still fed into a fixed refinement head. In parallel, the Mixture-of-Experts (MoE) paradigm~\cite{shazeer2017outrageously}, extended to vision tasks by V-MoE~\cite{vmoe2021} and subsequent variants~\cite{adamvmoe2023,lin2026yolo,vashkelis2026hi}, offers adaptive capacity through conditional computation, but existing applications mostly route tokens or patches rather than proposal-level features. Consequently, prevailing approaches optimize the neck and head in isolation and do not address the coupling between feature alignment and localization refinement.

We attribute the aforementioned bottleneck to two structural limitations. First, although bidirectional feature pyramids such as PAFPN~\cite{liu2018path} improve cross-scale information flow, their fusion operations still rely on simple element-wise addition, lacking adaptive mechanisms to dynamically reconcile mismatched semantic abstraction and spatial localization demands across diverse object scales. Crucially, during bidirectional propagation, bottom-level features---rich in fine-grained spatial details essential for precise localization---suffer information attenuation without channel-wise recalibration or spatial-coordinate-aware enhancement. Second, the refinement head in cascade architectures typically employs a single parametric pathway for all proposals irrespective of their scale, aspect ratio, or appearance complexity. This monolithic design forces the model to make a suboptimal trade-off between competing localization demands---for example, between the precise boundary refinement required by small objects and the global context modeling demanded by large objects---rather than adapting its refinement strategy to individual object characteristics.

To address these limitations, we propose AlignDet, a two-stage detector that enhances localization quality from both the neck and the head perspectives. We introduce an adaptive parallel attention network (APAN) that recalibrates cross-scale feature contributions through parallel attention mechanisms, strengthening spatial fidelity for large-object localization without sacrificing semantic richness. Complementarily, we design a cascade experts refinement head (CERHead) that replaces the final-stage monolithic regressor with a dynamic mixture-of-experts architecture, allowing specialized refinement pathways to be activated according to proposal-specific features. The two modules are complementary: APAN supplies better-aligned features, on which CERHead performs adaptive refinement.

The main contributions of this work are as follows:
\begin{itemize}
\item We identify and characterize the ``detectable but poorly localized'' bottleneck in two-stage detectors, linking the AP$_{50}$--AP$_{75}$ performance gap to structural deficiencies in feature pyramid aggregation and refinement head design.
\item We propose APAN, a parallel attention-enhanced feature pyramid that adaptively balances semantic and spatial information across scales, improving the baseline by $+2.2$ AP and $+5.4$ AP$_L$ when added alone.
\item We propose CERHead, a dynamic expert-based refinement head that enables scale-conditional regression through specialized pathways and a mean-probability load-balancing loss to prevent expert collapse, improving AP$_{75}$ by $+3.6$ when added alone.
\item Extensive experiments on MS COCO~\cite{lin2014microsoft}, PASCAL VOC~\cite{everingham2010pascal}, and the remote-sensing DIOR dataset~\cite{li2020dior} show that AlignDet achieves 43.6\% AP on COCO under the 12-epoch schedule, outperforming the 12-epoch Cascade R-CNN baseline by $+5.4$ AP, $+6.7$ AP$_{75}$, and $+11.3$ AP$_L$.
\end{itemize}

The remainder of this paper is organized as follows. Section~\ref{sec:related-work} reviews related work on generic detection, attention mechanisms, and mixture-of-experts. Section~\ref{sec:method} presents the proposed AlignDet framework, including APAN, CERHead, and the training objective. Section~\ref{sec:experiments-analysis} reports the experimental setup, comparison results, mechanism analysis, ablations, and qualitative evaluation. Section~\ref{sec:conclusion} concludes the paper and discusses limitations and future work.

\section{Related Work}
\label{sec:related-work}

This section reviews the mainstream advances in generic object detection, attention mechanisms, mixture-of-experts (MoE), and relevant enhancement strategies, and clarifies the limitations that motivate the proposed approach.

\subsection{Generic Object Detection}

Modern object detection is dominated by deep learning methods, which can be broadly categorized into four paradigms: two-stage, one-stage, Transformer-based, and large-model-guided frameworks, each with distinct trade-offs between localization precision and computational efficiency.

\noindent\textbf{Two-stage detectors} follow the proposal generation followed by classification pipeline and remain the de facto standard for high-precision detection. Early works from R-CNN~\cite{girshick2014rich} and Fast R-CNN~\cite{girshick2015fast} establish the region-based paradigm, while Faster R-CNN~\cite{ren2015faster} introduces the Region Proposal Network (RPN) to enable end-to-end training. A milestone in high-precision detection is Cascade R-CNN~\cite{cai2018cascade}, which demonstrates that cascading detection heads with progressively increasing IoU thresholds mitigates the distribution mismatch between training and inference, thereby improving localization quality.

Subsequent efforts to narrow the AP$_{50}$--AP$_{75}$ gap have pursued two principal directions. In feature-pyramid design, PANet~\cite{liu2018path} supplements the top-down path with a bottom-up counterpart to preserve low-level spatial details, and MRMNet~\cite{dong2024mrmnet} advances multi-scale fusion through residual multi-branch architectures. In regression-head design, cascade architectures and auxiliary regression objectives have been explored to improve strict localization. Despite these advances, two-stage detectors still face two fundamental limitations: (1) conventional feature pyramids fuse multi-scale features via simple element-wise addition, which cannot dynamically reconcile mismatched semantic abstraction and spatial localization demands; (2) cascade heads apply a single parametric pathway to all proposals regardless of scale or geometry, preventing scale-adaptive refinement.

\noindent\textbf{One-stage detectors} such as YOLO~\cite{redmon2016you}, SSD~\cite{liu2016ssd}, and RetinaNet~\cite{lin2017focal} reformulate detection as a single regression task to prioritize speed, yet the absence of explicit proposal-refinement stages inherently limits their boundary-regression precision under strict IoU criteria.

\noindent\textbf{Transformer-based detectors} including DETR~\cite{carion2020end} and Deformable DETR~\cite{zhu2020deformable} excel at global-context modeling, but their high computational cost, lengthy training schedules, and coarse query-to-feature interactions render them suboptimal for fine-grained spatial alignment. Although recent variants such as RF-DETR~\cite{rfdetr2026} narrow the speed-accuracy gap, their substantial computational overhead and complex training pipelines limit their practicality compared to classical two-stage frameworks.

\noindent\textbf{Large-model-guided detectors} harness vision-language pre-training for open-vocabulary detection, with notable examples including GLIP~\cite{li2022glip} and Grounding DINO~\cite{liu2023grounding}. While these methods have been further improved in recent iterations, they still require massive pre-training resources and involve a distinct accuracy-efficiency trade-off compared to specialized two-stage detectors on standard closed-set benchmarks.

\subsection{Attention Mechanisms in Detection}

Attention mechanisms enhance feature representation by adaptively emphasizing salient regions while suppressing backgrounds. This subsection traces the progression from channel-only attention to joint channel-spatial designs, and identifies their limitations for multi-scale detection.

\noindent\textbf{Channel attention} is first introduced in SE-Net~\cite{se2018}, which pioneers channel-wise recalibration via squeeze-and-excitation operations. Although effective at capturing inter-channel dependencies, SE-Net operates globally and \textit{neglects spatial layout}, constraining its utility for localization tasks that depend on fine-grained spatial structure.

\noindent\textbf{Channel-spatial combined attention} jointly models channel and spatial dependencies. In CBAM~\cite{cbam2018}, channel and spatial attention modules are sequentially stacked, yet this pipeline risks \textit{information distortion}: features suppressed at the channel stage may not be fully recovered during spatial recalibration. Coordinate attention (CA)~\cite{coordinate2021} encodes positional information through independent 1D pooling along horizontal and vertical axes, improving spatial awareness at minimal cost.

More recently, parallel dual-branch structures fuse channel and spatial cues without the suppression inherent in serial designs~\cite{ema2023}. CADFC attention~\cite{cadfc2025} further unifies remote and local contexts for lightweight backbone design. Nevertheless, most existing modules are designed for backbone classification or as plug-and-play components for single feature maps, rather than \textbf{tailored for bidirectional multi-scale feature fusion in the detection neck}. Existing designs therefore do not explicitly satisfy the simultaneous requirements of enhancing semantic richness from high-level features and preserving spatial fidelity from low-level features.

\subsection{Mixture of Experts in Visual Tasks}

The Mixture-of-Experts (MoE) paradigm~\cite{shazeer2017outrageously} scales model capacity through conditional computation, activating only a subset of experts per input while constraining inference cost. This property renders MoE particularly suitable for vision tasks characterized by highly diverse object geometries.

In the visual domain, V-MoE~\cite{vmoe2021} extends sparse MoE to vision Transformers via token-level routing, showing that conditional computation improves representation capacity without proportional computational overhead. Subsequent works explore task-specific adaptations: AdaMV-MoE~\cite{adamvmoe2023} applies MoE to multi-task learning, YOLO-Master~\cite{lin2026yolo} integrates sparse routing into real-time detection, and MD-MoE~\cite{mdmoe2025} reduces parameter redundancy through matrix decomposition. Mr. DETR++~\cite{zhang2025mrdetrinstructivemultiroute} introduces routing-aware MoE for Transformer detectors, improving training stability and expert utilization. These efforts validate MoE's potential for vision tasks, yet they predominantly rely on \textbf{patch-level or feature-level routing} over fixed spatial grids, lacking explicit awareness of instance-specific geometric properties.

HI-MoE~\cite{vashkelis2026hi} advances instance-aware routing by conditioning expert selection on object-level features within Transformer detectors; however, its routing operates on decoder queries rather than compact RoI-pooled representations, and it employs soft top-$k$ assignment without an explicit load-balancing constraint. Consequently, a significant research gap remains in applying instance-conditioned MoE to two-stage detectors, where RoI-pooled features naturally encode instance-level geometry and where hard top-1 sparse routing coupled with a mean-probability load-balancing loss offers a more direct mechanism for scale-adaptive specialization.

Moreover, naive routing strategies often suffer from \textbf{expert collapse}, wherein the gating network converges to a small subset of experts, degrading training stability and generalization. Prior work addresses this through two distinct mechanisms: diversity-enhancing objectives~\cite{lin2026yolo} enforce uniform expert usage via auxiliary losses on token-level assignment distributions, whereas expert regularization~\cite{zhang2025mrdetrinstructivemultiroute} penalizes imbalanced routing through entropy-based constraints on expert load. Unlike these approaches, which operate on patch or token grids and indirectly regulate balance through distributional penalties, our load-balancing auxiliary loss directly penalizes the sum of squared mean gating probabilities (Eq.~\ref{eq:loadbalance}), providing a compact signal that is natively compatible with top-1 sparse routing on RoI-pooled features. Effective MoE design for detection therefore requires instance-conditioned routing that respects the geometric diversity of proposals while maintaining balanced expert utilization.

Collectively, these lines of work still leave three gaps unaddressed: detection necks fuse multi-scale features through element-wise addition without joint channel--spatial recalibration tailored to bidirectional propagation; cascade heads apply a single parametric pathway to all proposals irrespective of instance geometry; and instance-conditioned MoE has yet to be combined with hard top-1 routing and an explicit load-balancing constraint in two-stage detectors. To close these gaps, we propose AlignDet, which couples APAN for bidirectional feature calibration with CERHead for scale-adaptive regression. We detail the proposed framework in the next section.

\section{Method}
\label{sec:method}

This section presents the problem definition, overall framework, two core innovative modules, training pipeline, and loss function of the proposed \textbf{adaptive feature aggregation and cascade expert refinement object detection model}. The method is designed to address the \textbf{easy-to-detect but hard-to-align} problem in complex scenarios by improving multi-scale feature alignment and performing decoupled bounding box regression for instances with distinct geometric properties.

\subsection{Problem Definition}

Given an input image $I$, the goal of generic object detection is to predict a set of axis-aligned bounding boxes $\{b_i\}$ and their corresponding class labels $\{c_i\}$ for all instances of interest. Despite remarkable progress in recent years, state-of-the-art detectors still suffer from two \textbf{tightly coupled inherent limitations} in complex real-world scenes, which are the primary causes of the persistent performance gap between AP$_{50}$ and AP$_{75}$. Feature misalignment acts as the upstream root cause that exacerbates regression distribution imbalance, while the scale-insensitive design of regression heads in turn masks the underlying feature-level deficiencies, forming a mutually reinforcing negative cycle.

\noindent\textbf{Adaptive multi-scale feature misalignment}: 
Although bidirectional feature pyramids pioneered by PANet~\cite{liu2018path} and their variants (e.g., BiFPN) have significantly improved cross-layer information flow, they rely on fixed or globally learned fusion weights to combine high-level semantic features and low-level spatial details. This one-size-fits-all fusion strategy fails to dynamically adjust the contribution of different layers according to instance scales and scene complexity, leading to semantic ambiguity for small objects and spatial blurring for large objects. Such feature misalignment fundamentally limits the upper bound of localization accuracy and is the root cause of downstream regression difficulties.

\noindent\textbf{Scale-imbalanced regression distribution mismatch}:
Current multi-scale detection heads, widely adopted in state-of-the-art detectors such as FCOS~\cite{tian2019fcos}, alleviate scale variance by assigning instances to different branches based on size, but they still learn independent regression parameters for each scale without modeling cross-scale geometric correlations (i.e., the inherent geometric relationships between objects of different scales in the same scene). More critically, the regression loss is dominated by medium-sized instances due to their overwhelming quantity in datasets, resulting in under-optimized regression distributions for extreme-scale objects (tiny and huge instances). This imbalance causes severe performance degradation when evaluating under high IoU thresholds, which directly manifests as the large gap between AP$_{50}$ and AP$_{75}$ in most detectors.

To address these two tightly coupled limitations, we propose a novel alignment-aware object detector named AlignDet, which introduces an APAN for dynamic instance-aware feature fusion and a CERHead for scale-balanced high-precision bounding box regression.

\subsection{Overall Architecture}

\begin{figure*}[pos=!t]
  \centering
  \includegraphics[width=\textwidth]{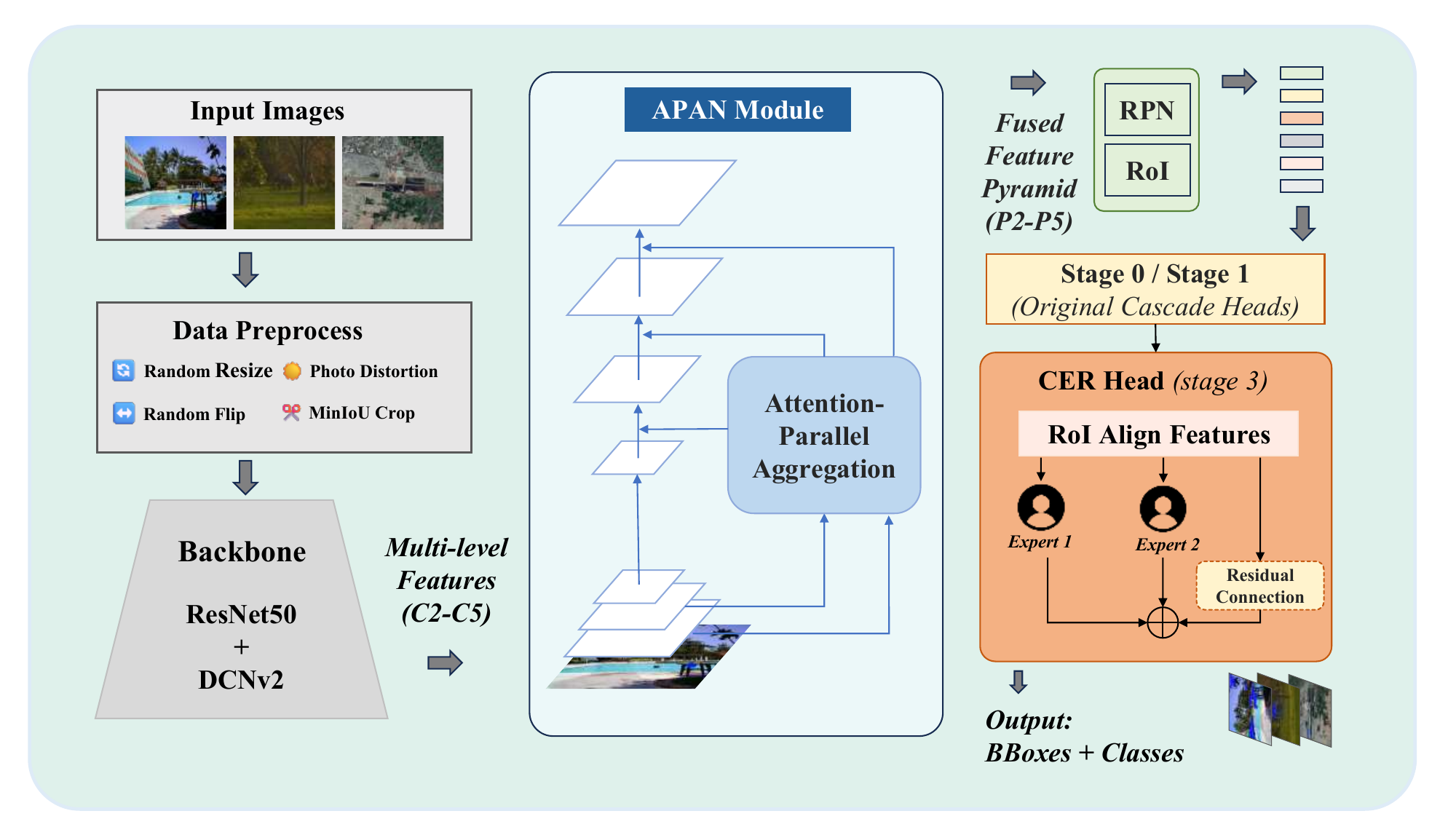}
  \caption{Overall architecture of the proposed AlignDet framework. A DCNv2-enhanced ResNet-50 backbone extracts multi-scale features $C_2$--$C_5$, which the Adaptive Parallel Attention Network (APAN) aggregates and calibrates into an aligned pyramid $N_2$--$N_6$. After the RPN and the first two cascade stages, the Cascade Experts Refinement Head (CERHead) replaces the conventional third-stage regressor with a mixture-of-experts refinement head.}
  \label{fig:architecture}
\end{figure*}

As illustrated in Fig.~\ref{fig:architecture}, AlignDet builds upon the Cascade R-CNN 
framework with two key modifications targeting the aforementioned tightly coupled 
limitations.

Given an input image, a ResNet-50 backbone enhanced with deformable convolutional networks v2 (DCNv2)~\cite{zhu2019deformable} first extracts hierarchical 
multi-scale features $\{C_l\}_{l=2}^{5}$. These features are then fed into the proposed 
APAN, which constructs a bidirectional feature 
aggregation path with top-down semantic propagation and bottom-up spatial detail 
supplementation. At each fusion node, APAN embeds a parallel channel--spatial attention 
module combining Squeeze-and-Excitation (SE)~\cite{se2018} and Coordinate Attention 
(CA)~\cite{coordinate2021} to dynamically recalibrate cross-scale feature contributions 
in a scale-aware manner. This produces an aligned six-level feature pyramid 
$\{N_l\}_{l=2}^{6}$, where $N_6$ is generated via an extra strided convolution on $N_5$ 
to extend the receptive field for large object detection.

The Region Proposal Network (RPN) operates on the aligned pyramid $\{N_l\}$ to generate 
initial object proposals, followed by the first two original cascade stages for 
progressive coarse localization and classification. In the final high-IoU stage, the 
proposed CERHead replaces the conventional monolithic 
regressor, decomposing regression into specialized expert branches to mitigate 
scale-imbalanced regression distribution mismatch and yielding high-precision bounding 
boxes and classification scores.

\begin{figure*}[pos=!t]
\centering
\includegraphics[width=\textwidth]{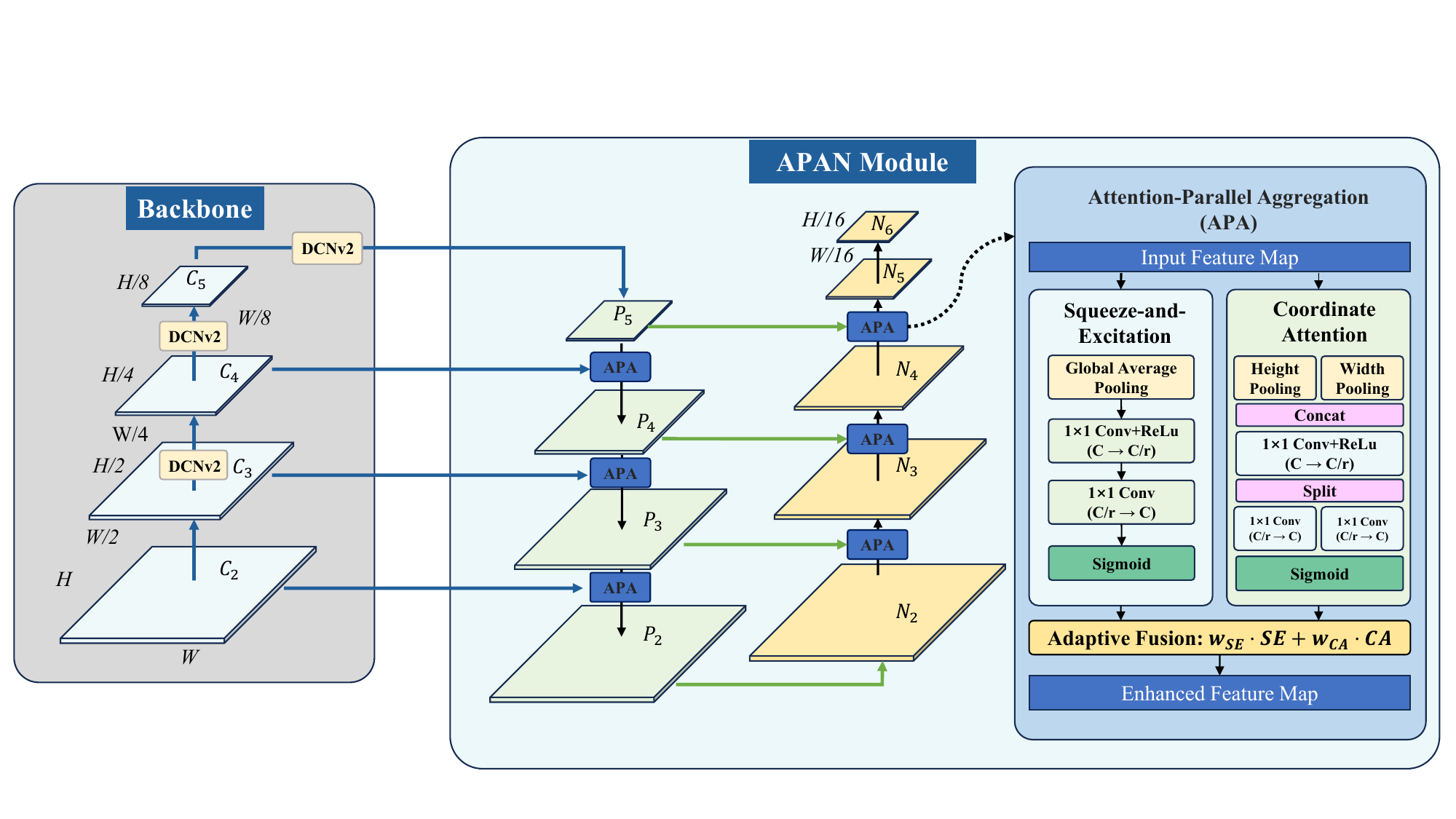}
\caption{Architecture of the proposed Adaptive Parallel Attention Network (APAN). A DCNv2-enhanced ResNet-50 backbone extracts $C_2$--$C_5$, which are aggregated through bidirectional top-down and bottom-up paths. The Attention-Parallel Aggregation (APA) module fuses squeeze-and-excitation (SE) and coordinate attention (CA) in parallel to produce the enhanced pyramid $N_2$--$N_6$.}
\label{fig:apan}
\end{figure*}
\subsection{Adaptive Parallel Attention Network (APAN)}

The standard FPN employs only a \textbf{uni-directional top-down path}, which lacks effective compensation for low-level spatial details. Although DCNv2 improves adaptability to geometric deformation, it operates only on a single scale and cannot resolve cross-layer misalignment. Moreover, simple element-wise sum fusion fails to suppress background noise or highlight critical target features. Therefore, APAN is proposed to achieve \textbf{bidirectional feature fusion} and \textbf{parallel attention enhancement} for robust multi-scale representation.

\subsubsection{Bidirectional Aggregation with Parallel Attention}

Structure. As shown in Fig.~\ref{fig:apan}, APAN takes the multi-scale backbone features $\{C_l\}_{l=2}^5$ as input and constructs a bidirectional feature aggregation path. The top-down pathway propagates high-level semantic information from $C_5$ to lower layers through progressive upsampling and lateral fusion, producing intermediate features $\{P_l\}_{l=2}^{5}$. The bottom-up pathway then takes $\{P_l\}_{l=2}^{5}$ as input and supplements fine-grained spatial details back to higher layers through downsampling fusion, yielding the final enhanced feature pyramid $\{N_l\}_{l=2}^{6}$. Unlike conventional bidirectional pyramids that use fixed fusion weights, APAN embeds a parallel attention module at each fusion node. This module combines Squeeze-and-Excitation (SE) channel attention~\cite{se2018} and Coordinate Attention (CA) spatial attention~\cite{coordinate2021} in a dual-branch design, dynamically recalibrating the contribution of each feature level based on scale-specific context. The resulting $\{N_l\}_{l=2}^{6}$ simultaneously preserves semantic richness and spatial fidelity.

\subsubsection{Adaptive Feature Fusion}

The top-down path first reduces $C_5$ to 256 channels via $1\times1$ convolution, then sequentially upsamples and fuses features with lateral connections. At each fusion node, the embedded \textbf{APA module} dynamically recalibrates cross-layer feature contributions by generating channel- and spatial-aware calibration weights, thereby amplifying semantically salient features while suppressing background noise.

The bottom-up path takes $P_2$ as input, performs downsampling fusion via $3\times3$ convolution (stride $= 2$, 256 channels), and applies APA again at each node. An extra $3\times3$ convolutional layer (stride $= 2$) on $N_5$ generates $N_6$ to extend the receptive field.

APA is a dual-branch parallel structure:
\begin{itemize}
\item \textbf{SE branch}: Captures global channel-wise dependencies via global average pooling followed by a bottleneck MLP, producing per-channel recalibration weights.
\item \textbf{CA branch}: Decomposes 2D spatial information into complementary horizontal and vertical 1D positional encodings via separate spatial-dimension pooling, enabling precise long-range spatial localization.
\end{itemize}
Let $\mathbf{A}_{\mathrm{SE}}$ and $\mathbf{A}_{\mathrm{CA}}$ denote the attention maps produced by the SE and CA branches, respectively, and let $w_{\mathrm{SE}}$ and $w_{\mathrm{CA}}$ denote learnable scalar weights. The two maps are fused as
\begin{equation}
    \mathbf{A} = w_{\mathrm{SE}} \cdot \mathbf{A}_{\mathrm{SE}} + w_{\mathrm{CA}} \cdot \mathbf{A}_{\mathrm{CA}},
    \label{eq:apa}
\end{equation}
where $w_{\mathrm{SE}} + w_{\mathrm{CA}} = 1$ is enforced by a softmax over a global-pooled descriptor. The fused map $\mathbf{A}$ recalibrates the input feature $\mathbf{F}$ through a residual connection $\mathbf{F} \leftarrow \mathbf{F} + \mathbf{F} \odot \mathbf{A}$. This adaptive weighting dynamically balances channel-wise and spatial-wise recalibration strengths based on the input feature context, avoiding rigid hand-crafted aggregation rules and allowing the network to selectively emphasize the most discriminative attention cues for objects at different scales.

\subsection{Cascade Experts Refinement Head (CERHead)}

In the standard Cascade R-CNN, each cascade stage possesses its own classifier and regressor~\cite{cai2018cascade}. 
However, within a single stage, the same regressor is applied to all proposals regardless of their geometric characteristics (\textit{e.g.}, scale, aspect ratio, or occlusion pattern). 
Consequently, the regression targets for small, medium, and large objects are entangled in a shared parameter space, which degrades localization accuracy under high IoU thresholds (\textit{e.g.}, $0.7$). 
To address this limitation, we replace the third-stage head (IoU $=0.7$) with the proposed CERHead, which performs scale-conditional regression via dynamic expert routing.

\begin{figure*}[pos=!t]
\centering
\includegraphics[width=\textwidth]{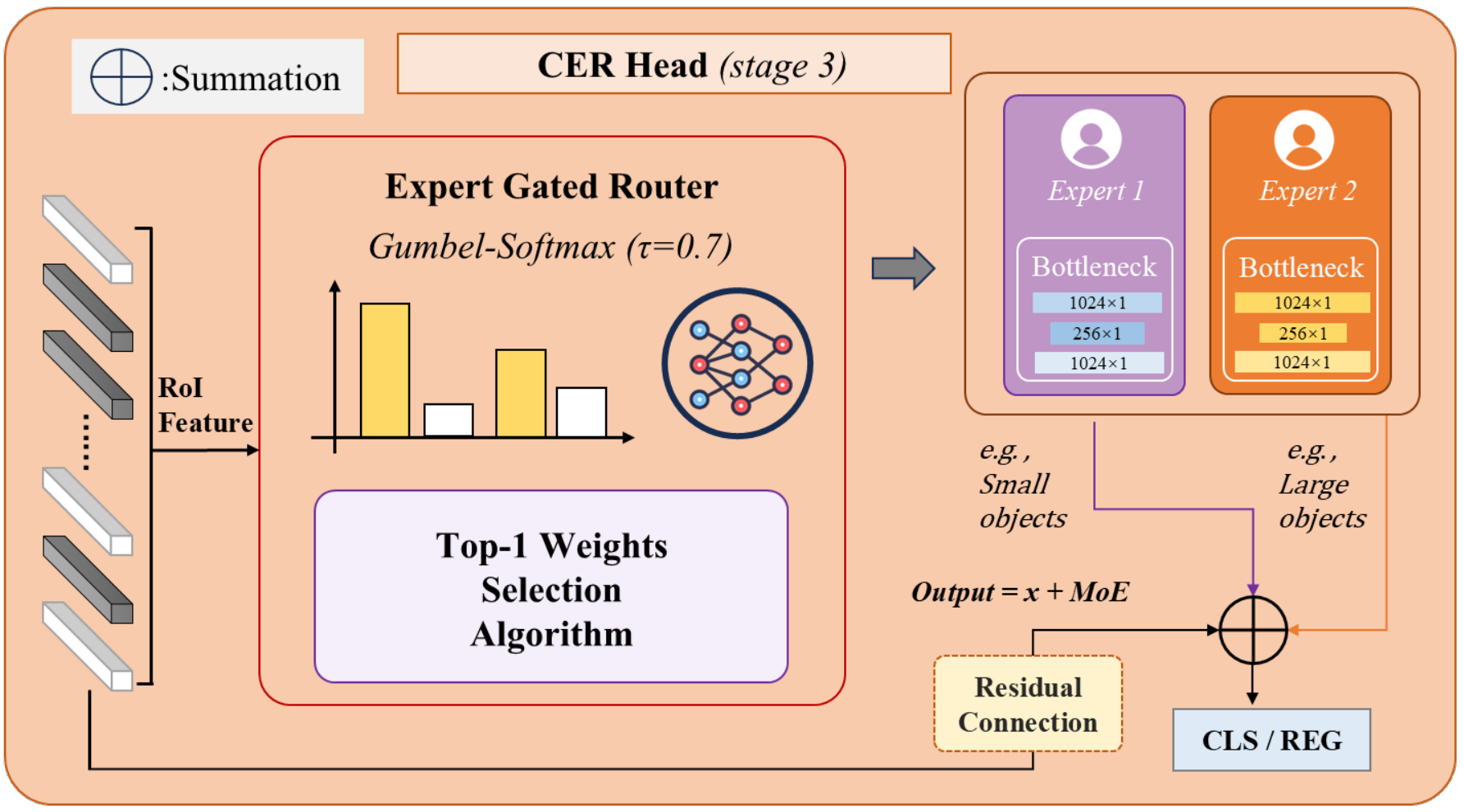}
\caption{Architecture of the proposed Cascade Experts Refinement Head (CERHead). Replacing the third cascade stage, a lightweight gating network routes each RoI-aligned feature to one of two specialized experts; the expert-enhanced features are fused with the input via a residual connection before final classification and regression.}
\label{fig:cerhead}
\end{figure*}

\subsubsection{Cascade Structure}

As shown in Fig.~\ref{fig:cerhead}, the first two stages of Cascade R-CNN are preserved with IoU thresholds of $0.5$ and $0.6$ to filter low-quality proposals and complete coarse alignment. Only the third stage (IoU $=0.7$) is replaced with CERHead for fine-grained regression.

\subsubsection{MoE Dynamic Routing}

CERHead introduces a sparse Mixture-of-Experts (MoE) mechanism with two specialized branches:
\begin{itemize}
    \item \textbf{Expert 1}: targets small objects, capturing fine textures and precise localization cues.
    \item \textbf{Expert 2}: targets large or occluded objects, modeling global structure and context information.
\end{itemize}
Each expert adopts a lightweight bottleneck: $1024 \rightarrow 256 \rightarrow 1024$.

Notably, medium-sized instances are not assigned to a dedicated expert. Instead, the gating network learns a soft partition of the regression space based on feature characteristics rather than explicit scale binning. Empirically, medium objects are naturally routed to the expert whose learned manifold better aligns with their regression targets, avoiding the need for an additional branch and keeping the model compact.

\subsubsection{Expert Assignment}

Let $x \in \mathbb{R}^{1024}$ denote the RoI-aligned feature vector fed into the third stage. A lightweight gating network computes routing logits $\{z_j\}_{j=1}^{2}$ via a linear projection $z_j = w_j^{\top} x$, where $w_j \in \mathbb{R}^{1024}$ is a learnable weight vector for expert $j$. To enable sparse Top-1 selection during training, we adopt the Gumbel-Softmax trick~\cite{jang2016categorical} with temperature $\tau=0.7$:
\begin{equation}
    g_j(x) = \frac{\exp\bigl((z_j + \epsilon_j) / \tau\bigr)}{\sum_{l=1}^{2}\exp\bigl((z_l + \epsilon_l) / \tau\bigr)},
    \label{eq:gumbel}
\end{equation}
where $\epsilon_j \sim \mathrm{Gumbel}(0,1)$ is an i.i.d. noise sample. At inference time, the noise is removed and the gate collapses to a hard Top-1 selection.

Let $E_j(\cdot)$ denote the transformation implemented by expert $j$, and let $y \in \mathbb{R}^{1024}$ denote the refined RoI feature vector. The output feature is fused with the input via a residual connection:
\begin{equation}
    y = x + \sum_{j=1}^{2} g_j(x) \cdot E_j(x).
    \label{eq:residual}
\end{equation}
Because only one expert is activated (Top-1), the summation in Eq.~\eqref{eq:residual} reduces to a single term at inference.

\paragraph{Load-balancing auxiliary loss.} Even with only two experts, we observe a tendency for the router to collapse to a single dominant expert during early training. To prevent this, we introduce a load-balancing auxiliary loss adapted from~\cite{shazeer2017outrageously}:
\begin{equation}
    \mathcal{L}_{\text{aux}} = K \cdot \sum_{j=1}^{K} P_j^{2},
    \label{eq:loadbalance}
\end{equation}
where $K=2$ is the number of experts and $P_j$ is the mean gating probability for expert $j$ averaged over the batch. Since the gating probabilities sum to one, $\sum_{j=1}^{K} P_j^{2}$ attains its minimum under uniform routing ($P_j = 1/K$) and grows as the router concentrates mass on a single expert, thereby encouraging balanced expert utilization. We set $\alpha=0.001$ in all experiments.

\subsection{Training Pipeline and Loss Function}

The model is trained end-to-end with the total loss:
\begin{equation}
\mathcal{L}_{\text{total}} = \mathcal{L}_{\text{rpn}} + \mathcal{L}_{\text{cls}}^{(1,2,3)} + \mathcal{L}_{\text{reg}}^{(1,2,3)} + \alpha \cdot \mathcal{L}_{\text{aux}},
\end{equation}
where $\mathcal{L}_{\text{rpn}}$ is the RPN classification and regression loss; $\mathcal{L}_{\text{cls}}$ is the cross-entropy classification loss of three cascade stages; $\mathcal{L}_{\text{reg}}$ is the Smooth L1 regression loss of three cascade stages; and $\mathcal{L}_{\text{aux}}$ is the MoE load-balancing auxiliary loss.

The pseudo-code of AlignDet for an epoch is summarized in Algorithm \ref{alg:training}.

\begin{algorithm}[t]
\caption{Training Procedure of AlignDet}
\label{alg:training}
\begin{algorithmic}[1]
\Require Image batch $I$, pre-trained backbone
\Ensure Refined bounding boxes and classification scores
\State Initialize APAN, CERHead, and optimizer
\For{each training iteration}
    \State Apply standard augmentations to $I$
    \State Extract multi-scale features $C_2$--$C_5$ using the DCNv2-enhanced ResNet-50 backbone
    \State Generate aligned feature pyramid $N_2$--$N_6$ via the proposed APAN module
    \State Generate region proposals (RoIs) via RPN
    \For{stage $= 1, 2$}
        \State Perform coarse classification and regression
    \EndFor
    \State Extract RoI features and feed them to CERHead
    \State Gating network selects the Top-1 expert
    \State Obtain expert-enhanced features via residual connection
    \State Compute training losses: $\mathcal{L}_{\text{cls}}$, $\mathcal{L}_{\text{reg}}$, and $\mathcal{L}_{\text{aux}}$
    \State Back-propagate gradients and update parameters
\EndFor
\end{algorithmic}
\end{algorithm}

\section{Experiments and Analysis}
\label{sec:experiments-analysis}

In this section, we first present the datasets employed in our experiments. We then elaborate on the implementation details. Finally, we verify the effectiveness of the proposed method through comprehensive comparisons with state-of-the-art approaches and ablation studies.

\subsection{Datasets}

To comprehensively evaluate the proposed method, we conduct experiments on three benchmark datasets with distinct characteristics: MS COCO for primary evaluation, and PASCAL VOC and DIOR for cross-domain generalization validation.

\noindent\textbf{MS COCO.} As the gold standard for general object detection, MS COCO 2017~\cite{lin2014microsoft} forms the basis of our main experiments. It includes 118k training images, 5k validation images, 80 categories, and 1.5M+ instances. We report standard COCO metrics: AP@0.5:0.95, AP$_{50}$, AP$_{75}$, and scale-specific APs.

\noindent\textbf{PASCAL VOC.} The PASCAL VOC dataset~\cite{everingham2010pascal} validates our method's cross-domain generalization. We train on the combined VOC07+12 trainval set, test on the VOC2007 test set, and report AP$_{50}$ and AP$_{75}$ across its 20 object categories.

\noindent\textbf{DIOR.} The DIOR remote sensing dataset~\cite{li2020dior} evaluates aerial domain robustness, featuring 23,463 images and 20 categories with unique challenges (tiny objects, arbitrary orientations). We use a 70/20/10 training/validation/test split (16,425/4,692/2,346 images) and report the same comprehensive metrics as COCO; unless otherwise specified, our main-text DIOR results are reported on the validation split, while the held-out test-split results are provided in Appendix~\ref{app:dior-full}.

\subsection{Experimental Settings}
\label{sec:settings}

We adopt an ImageNet~\cite{deng2009imagenet}-pre-trained ResNet-50~\cite{he2016deep} backbone with the stem and first residual stage frozen, and integrate DCNv2~\cite{zhu2019deformable} into stages $C_3$--$C_5$. Our proposed APAN enhances the feature pyramid with parallel squeeze-and-excitation (SE) and coordinate attention (CA) modules, which jointly model channel and spatial dependencies. The detection head follows a three-stage cascade: the first two stages use standard fully-connected heads, while the third employs our CERHead with 2 experts and top-1 routing.

All models are trained with the $1\times$ schedule (12 epochs) at $1333\times800$ resolution using SGD optimization (initial learning rate $8\times10^{-3}$, momentum $0.9$, weight decay $10^{-4}$). A 500-iteration linear warm-up is applied, followed by $0.1\times$ learning rate decays at epochs 8 and 11. We employ mixed-precision training and EMA. The detection head learning rate is doubled with respect to the backbone. Standard data augmentation includes random resizing ($[0.5, 2.0]$), photometric distortion, MinIoU cropping, and horizontal flipping ($p=0.5$). All models are trained on four NVIDIA RTX 4090 D GPUs with a per-GPU batch size of 10 (effective batch size 40) using MMDetection with PyTorch 2.1.2, and the random seed is fixed to 0. Following common practice in short-schedule detection benchmarks, all results are reported from a single training run per configuration without variance estimates, so small margins should be interpreted cautiously. Main experiments are conducted on COCO 2017 (train2017/val2017), with generalization tests on PASCAL VOC 2007 and DIOR; unless otherwise specified, COCO and VOC use 12 epochs at $1333\times800$, while DIOR uses 24 epochs at $800\times800$.

\subsection{Comparison with State-of-the-Art}

\subsubsection{Main Results on COCO}

\begin{table*}[pos=!t]
\centering
\caption{Comparison with representative object detectors and feature-fusion modules on COCO \texttt{val2017} (box AP, \%). All methods use single-model single-scale inference. Bold indicates the best value in each column among all listed results; the training protocols differ across sources (see notes).}
\label{tab:sota-coco}
{\rmfamily\footnotesize
\setlength{\tabcolsep}{5pt}
\begin{tabular}{@{}llrrrrrrl@{}}
\toprule
\textbf{Method} & \textbf{Backbone} & \textbf{AP} & \textbf{AP$_{50}$} & \textbf{AP$_{75}$} & \textbf{AP$_S$} & \textbf{AP$_M$} & \textbf{AP$_L$} & \textbf{Epochs/Iters} \\
\midrule
\multicolumn{9}{l@{}}{\textit{Two-stage detectors}} \\
Faster R-CNN (NeurIPS'15)~\cite{ren2015faster} & ResNet-50-FPN & 37.4 & 58.1 & 40.1 & 21.2 & 41.0 & 48.1 & 12 \\
Cascade R-CNN (CVPR'18)~\cite{cai2018cascade} & ResNet-50-FPN & 40.3 & 59.4 & 43.7 & 22.9 & 43.7 & 54.1 & 280k iters \\
Cascade R-CNN$^{\ddagger}$ (CVPR'18)~\cite{cai2018cascade} & ResNet-50-FPN & 38.2 & 57.0 & 41.4 & 22.7 & 41.9 & 47.9 & 12 \\
\makecell[l]{Cascade R-CNN + ssFPN\\(Sensors'23)}~\cite{tblref2} & ResNet-50-FPN & 43.2 & 60.8 & 47.1 & 25.8 & 46.6 & 56.4 & 270k iters \\
PGN-Cascade-RCNN (ICFEICT'23)~\cite{tblref11} & ResNet-50-FPN & 42.0 & 60.1 & 47.3 & 24.0 & 44.9 & 53.5 & 12 \\
\makecell[l]{Faster R-CNN + MRLA-L\\(ICLR'23)}~\cite{tblref4} & ResNet-50 & 40.4 & 61.5 & 44.0 & 24.2 & 44.1 & 52.7 & 12 \\
\makecell[l]{Faster R-CNN + DLA-L\\(IJCAI'24)}~\cite{tblref9} & ResNet-50-FPN & 40.6 & 61.6 & 44.2 & 24.5 & 44.2 & 52.9 & 12 \\
\makecell[l]{Faster R-CNN + CMFPN\\(Tiny Papers @ ICLR'24)}~\cite{tblref5} & ResNet-50 & 39.0 & 60.5 & 42.3 & 22.9 & 42.2 & 51.6 & 12 \\
GMConv (TNNLS'25)~\cite{tblref12} & ResNet-50-FPN & 40.7 & 58.9 & 44.3 & 22.8 & 44.3 & 53.0 & \textemdash \\
\makecell[l]{Cascade R-CNN + AGPF-B\\(arXiv'26)}~\cite{tblref13} & ResNet-50 & 42.9 & 61.9 & \textemdash & \textbf{26.0} & \textemdash & \textemdash & 12 \\
\makecell[l]{Faster R-CNN + KCLA\\(arXiv'26)}~\cite{tblref7} & ResNet-50 & 40.2 & 61.4 & 43.8 & 24.4 & 44.0 & 52.2 & 12 \\
\midrule
\multicolumn{9}{l@{}}{\textit{One-stage detectors}} \\
RetinaNet (ICCV'17)~\cite{lin2017focal} & ResNet-50-FPN & 36.5 & 55.4 & 39.1 & 20.3 & 40.2 & 48.1 & 12 \\
FCOS (ICCV'19)~\cite{tian2019fcos} & ResNet-50-FPN & 38.6 & 57.4 & 41.8 & 22.5 & 42.8 & 48.9 & 12 \\
TOOD (ICCV'21)~\cite{feng2021tood} & ResNet-50-FPN & 42.3 & 59.8 & 46.0 & 24.5 & 46.0 & 54.0 & 12 \\
YOLOv12-N (NeurIPS'25)~\cite{tblref15} & YOLOv12-N & 40.5 & 56.6 & 43.7 & 20.2 & 45.2 & 58.2 & 600 \\
\midrule
\multicolumn{9}{l@{}}{\textit{DETR-family detectors}} \\
DETR (ECCV'20)~\cite{carion2020end} & ResNet-50 & 42.0 & 62.4 & 44.2 & 20.5 & 45.8 & 61.1 & 500 \\
DN-DETR (CVPR'22)~\cite{li2022dndetr} & ResNet-50 & 43.4 & 63.0 & 47.2 & 24.8 & \textbf{47.7} & 59.4 & 12 \\
LW-DETR-Tiny (arXiv'24)~\cite{tblref16} & LW-DETR-Tiny & 42.6 & \textemdash & \textemdash & \textemdash & \textemdash & \textemdash & 50$^{\ast}$ \\
D-FINE-N (ICLR'25)~\cite{tblref17} & D-FINE-N & 42.8 & 60.2 & 45.4 & 22.8 & 46.8 & \textbf{61.9} & \textemdash \\
\midrule
\rowcolor{gray!20}
AlignDet (Ours) & ResNet-50 & \textbf{43.6} & \textbf{63.3} & \textbf{48.1} & 24.7 & 47.0 & 59.2 & 12 \\
\rowcolor{gray!20}
$\Delta$ vs. Cascade R-CNN$^{\ddagger}$ & & (+5.4) & (+6.3) & (+6.7) & (+2.0) & (+5.1) & (+11.3) & \textemdash \\
\bottomrule
\end{tabular}}
\par\smallskip
\begin{minipage}{\textwidth}
\rmfamily\footnotesize
Results are reported as published under heterogeneous settings (backbones and schedules), with backbone names following the source; \textemdash{} denotes unreported values, and Epochs/Iters are as stated in the source. $^{\ddagger}$: our 12-epoch re-implementation without extra fusion modules; its 2.1 AP gap to the published 280k-iteration Cascade R-CNN reflects the shorter schedule. Relative to this baseline, AlignDet improves AP$_{75}$ by 6.7 points, mainly from the MoE dynamic routing and channel attention. $^{\ast}$: fine-tuned from COCO pre-trained weights.
\end{minipage}
\end{table*}
Table~\ref{tab:sota-coco} presents a comprehensive comparison between AlignDet and representative object detectors and feature-fusion modules on the COCO \texttt{val2017} benchmark. All methods use single-model single-scale inference; unless otherwise specified, competing methods adopt ResNet-50-level backbones and are evaluated under the standard $1\times$ training schedule (12 epochs), while entries with other backbones or schedules (e.g., YOLOv12-N, LW-DETR-Tiny, and D-FINE-N) are quoted as published with their settings listed in the table. The original Cascade R-CNN result (40.3\% AP) is obtained with a 280k-iteration schedule, whereas our re-implemented baseline under the same 12-epoch protocol achieves 38.2\% AP and serves as the controlled reference for all module ablations. Our method achieves 43.6\% AP, outperforming all compared non-Transformer detectors under comparable short-schedule settings as well as the strongest Transformer-based counterpart DN-DETR (43.4\% AP). The module-wise ablation in Table~\ref{tab:ablation_coco} further shows that APAN and CERHead provide complementary improvements, indicating that the overall advantage arises from the combination of scale-aware feature alignment and dynamic localization refinement.

\noindent\textbf{Localization performance.} A central objective of AlignDet is to address the localization bottleneck inherent in dense detectors. This is directly reflected in the AP$_{75}$ metric, where our method attains 48.1\%. This result surpasses competitors including PGN-Cascade-RCNN (47.3\%)~\cite{tblref11}, DN-DETR (47.2\%)~\cite{li2022dndetr}, Cascade R-CNN + ssFPN (47.1\%)~\cite{tblref2}, TOOD (46.0\%)~\cite{feng2021tood}, and FCOS (41.8\%)~\cite{tian2019fcos}, indicating that the proposed design effectively strengthens strict localization accuracy.

\noindent\textbf{Comparison with Transformer-based detectors.}
Within the Transformer family, a clear accuracy--efficiency spectrum is observed.
DETR~\cite{carion2020end} achieves 42.0\% AP and 44.2\% AP$_{75}$ but requires a 500-epoch training schedule.
DN-DETR~\cite{li2022dndetr} reaches 43.4\% AP and 47.2\% AP$_{75}$ under the 12-epoch schedule, while lightweight variants such as LW-DETR-Tiny (42.6\% AP, fine-tuned from COCO pre-trained weights)~\cite{tblref16} and D-FINE-N (42.8\% AP and 45.4\% AP$_{75}$)~\cite{tblref17} remain below AlignDet in AP.
AlignDet occupies a favorable position in this landscape, delivering competitive accuracy while maintaining a fully convolutional architecture, moderate complexity, and requiring only 12 training epochs.

\noindent\textbf{Relative improvement and efficiency.} Compared with our re-implemented Cascade R-CNN baseline (38.2\% AP), AlignDet yields a 5.4-point improvement, accompanied by a controlled increase in FLOPs (234G vs.\ 180G). We further evaluate the accuracy--efficiency trade-off quantitatively: AlignDet achieves 0.57 AP per 1M parameters and 0.186 AP per 1G FLOPs. While the absolute parameter count exceeds that of lightweight one-stage detectors, this stems from the MoE dynamic routing and channel attention modules. The resulting AP$_{75}$-to-Params ratio of 0.629 is notably high among 12-epoch detectors, reflecting the design priority on precise bounding box regression.

Table~\ref{tab:sota-coco} further compares AlignDet with representative feature-fusion modules and recent detectors. Among the fusion-based entries, Cascade R-CNN + ssFPN (43.2\% AP)~\cite{tblref2}, PGN-Cascade-RCNN (42.0\% AP)~\cite{tblref11}, and Cascade R-CNN + AGPF-B (42.9\% AP)~\cite{tblref13} improve over the standard Cascade R-CNN baseline, yet AlignDet attains the highest AP (43.6\%), AP$_{50}$ (63.3\%), and AP$_{75}$ (48.1\%) in the table. Under our 12-epoch COCO val2017 protocol, AlignDet raises AP$_{50}$ from 57.0 to 63.3 and AP$_{75}$ from 41.4 to 48.1 over our reimplemented baseline.

\subsubsection{Performance on PASCAL VOC}

We compare AlignDet with mainstream object detectors on the PASCAL VOC 2007 test set under the official VOC evaluation protocol (mAP@IoU $=0.5$), with results summarized in Table~\ref{tab:sota-voc}. Values are quoted as published and the corresponding backbones and training epochs are listed in the table; unless noted otherwise, the 12-epoch ResNet-50 entries follow the $1\times$ schedule with single-model single-scale inference.

AlignDet achieves 80.5\% mAP, improving over our re-implemented Cascade R-CNN baseline (77.5\%) by 3.0 points and exceeding the best listed 12-epoch ResNet-50-FPN one-stage detector TOOD (76.2\%) by 4.3 points. It also outperforms the Transformer-based DAB-DETR~\cite{liu2022dabdetr} (74.5\% mAP with ResNet-50-DC5 and 50-epoch training) and LW-DETR (77.0\% mAP; 4-class VOC07+12 re-split, for reference only). Higher values in the table come from entries with different training protocols or backbones: Faster R-CNN + CFPN~\cite{xie2023cfpn} reports 81.1\% mAP with an unreported schedule, and MaskYOLO12-n~\cite{hong2026maskanynet} reaches 82.87\% mAP with a YOLO12-n backbone trained for 300 epochs. The 77.5\% and 80.5\% entries are our own 12-epoch reproductions under identical settings; external comparisons are restricted to methods whose protocols can be verified.

\begin{table*}[pos=!t]
\centering
\footnotesize
\setlength{\tabcolsep}{3.5pt}
\caption{Comparison with mainstream object detectors on PASCAL VOC 2007 test (mAP@IoU=0.5, \%).
Values are reported as published; bold marks the best mAP; $^{\ddagger}$: our 12-epoch re-implementation;
\textemdash{}: not reported; LW-DETR uses a 4-class VOC07+12 re-split, for reference only.}
\label{tab:sota-voc}
\rmfamily
\begin{tabular}{@{}llrr@{}}
\toprule
\textbf{Method} & \textbf{Backbone} & \textbf{mAP} & \textbf{Epochs} \\
\midrule
\multicolumn{4}{@{}l@{}}{\textit{Two-stage detectors}} \\
Faster R-CNN (NeurIPS'15)~\cite{ren2015faster} & ResNet-50-FPN & 73.2 & 12 \\
Cascade R-CNN$^{\ddagger}$ (CVPR'18)~\cite{cai2018cascade} & ResNet-50-FPN & 77.5 & 12 \\
SimCLR+RC (CVPR'22)~\cite{wang2022rethinking} & ResNet-50-C4 & 78.0 & 12 \\
Faster R-CNN + CFPN (ACM TOMM'23)~\cite{xie2023cfpn} & ResNet-50 & 81.1 & \textemdash \\
MACL (ICML'23)~\cite{huang2023model} & ResNet-50-C4 & 79.7 & 12 \\
Compact Sparse R-CNN (AIP Adv.'23)~\cite{he2023compact} & ResNet-50 & 79.6 & 4 \\
Faster R-CNN + HA-FPN (Sensors'23)~\cite{dang2023hafpn} & ResNet-50 & 77.0 & \textemdash \\
\midrule
\multicolumn{4}{@{}l@{}}{\textit{One-stage detectors}} \\
FCOS (ICCV'19)~\cite{tian2019fcos} & ResNet-50-FPN & 73.5 & 12 \\
TOOD (ICCV'21)~\cite{feng2021tood} & ResNet-50-FPN & 76.2 & 12 \\
YOLO-SK (Heliyon'24)~\cite{wang2024yolosk} & CSPDarknet53 & 79.1 & 300 \\
MaskYOLO12-n (AAAI'26)~\cite{hong2026maskanynet} & YOLO12-n & \textbf{82.87} & 300 \\
\midrule
\multicolumn{4}{@{}l@{}}{\textit{Transformer-based}} \\
DAB-DETR (ICLR'22)~\cite{liu2022dabdetr} & ResNet-50-DC5 & 74.5 & 50 \\
LW-DETR (Complex Intell. Syst.'25)~\cite{song2025lwdetr} & PP-LCNet & 77.0 & 100 \\
\midrule
\rowcolor{gray!20}
AlignDet (Ours) & ResNet-50 & 80.5 & 12 \\
\rowcolor{gray!20}
$\Delta$ vs. Cascade R-CNN$^{\ddagger}$ & & (+3.0) & \textemdash \\
\bottomrule
\end{tabular}
\end{table*}

\subsubsection{Performance on DIOR}

We further evaluate the generalization capability of AlignDet on the DIOR aerial imagery dataset, with results summarized in Table~\ref{tab:sota-dior}.
As a complementary benchmark to VOC, this evaluation emphasizes overall detection accuracy and the model's capacity for precise large-object localization in overhead scenes.
Since single-threshold results are dominant in the DIOR literature, Table~\ref{tab:sota-dior} reports COCO-style AP$_{50}$ as the primary metric and supplements AP and AP$_{75}$ where reported, including only methods that report COCO-style AP$_{50}$; methods reporting only VOC-style mAP@0.5 are omitted because the two protocols are not interchangeable. Because the source papers use different splits, a Split column is added: ``Official'' denotes the official 11,738-image DIOR test split, ``Other'' denotes a split other than the official test split, and ``Val 4,692'' denotes our held-out validation split (70/20/10 re-split). Rows with different splits are not directly comparable, so our results are compared primarily against our re-implemented Faster R-CNN and Cascade R-CNN under the same split. Appendix Table~\ref{tab:sota-dior-full} provides the COCO-style full-metric comparison for all listed methods that report AP, AP$_{50}$, and AP$_{75}$, together with our held-out test-split results (2,346 images), and the controlled same-protocol comparison is reported in Table~\ref{tab:ablation_cross}.
On our held-out validation split (4,692 images), AlignDet achieves 82.3\% COCO-style AP$_{50}$, compared with 77.8\% for our re-implemented Cascade R-CNN baseline (+4.5 points).
Among the external entries, PIR-SBFR reports the highest single-threshold value (84.9\% AP$_{50}$) but uses a YOLOv11n host with 640$\times$640 inputs, 200 epochs, and sensor-to-inference routing metadata, which differs substantially from the standard detector protocol; it is therefore listed in a separate, non-comparable block of Table~\ref{tab:sota-dior}. PSWP-DETR reports 83.5\% AP$_{50}$ (72 epochs) but does not report results on the official test split (its Table~VII reports AP$^{\mathrm{val}}$ under a random 11,725/11,738 split); LA-YOLOv3 reaches 80.8\% under 416$\times$416 inputs, 200 epochs, and an ``Other'' split; and Deformable DETR reaches 80.0\% (50 epochs, split not verifiable). PCViT reaches 80.25\% (PCViT+FRPN, 1024$\times$1024, 24 epochs), but its official configuration evaluates on the 5,863-image val subset; HAE-Net reports 76.2\% (YOLO11s preceded by a local--global defogging front-end, 640$\times$640, 320 epochs, official split); DCA-Net reports 71.6\% (YOLOv8n, 800$\times$800, 80 epochs, official split); and DS2D2 reports 70.9\% (a ResNet-18 student distilled from a ResNet-101 teacher on a Faster R-CNN, 24 epochs, official split), which is a knowledge-distillation framework rather than a new two-stage detector architecture; DS2D2 additionally reproduces the general distillation baselines FGD~\cite{yang2022fgd}, FreeKD~\cite{zhang2024freekd}, and InsDist~\cite{li2023insdist} under the same protocol, all landing at 69.8--70.2\% AP$_{50}$. The entries with a confirmed official 11,738-image test split and standard training settings (DS2D2, Lurker, FCDet, DCA-Net, HAE-Net, and DINO-SE-SD) report 70.9--76.2\% AP$_{50}$; because their split differs from our held-out validation split, we do not claim a direct numerical ranking against our 82.3\% result.
Under the COCO-style protocol, AlignDet attains 58.8\% AP (IoU 0.50:0.95), 65.7\% AP$_{75}$, and 73.4\% AP$_L$. Appendix Table~\ref{tab:sota-dior-full} places these results alongside PIR-SBFR (65.5/84.9/70.7), PSWP-DETR (62.2/83.5/67.5), and LA-YOLOv3 (59.8/80.8/64.2), whose training protocols and, for the latter two, split confirmation differ from ours; AlignDet remains the strongest 24-epoch ResNet-50 detector in both tables. The AP$_{75}$ and AP$_L$ improvements are further supported by the same-protocol DIOR ablation (Table~\ref{tab:ablation_cross}), which shows gains of +7.0 and +7.2 points over the Cascade R-CNN baseline. On the independent held-out test split (2,346 images), AlignDet also improves over Cascade R-CNN on all three metrics (AP 53.96 vs.\ 51.96, AP$_{50}$ 78.12 vs.\ 77.27, AP$_{75}$ 60.17 vs.\ 57.08).
Because no verifiable public result for a pure two-stage detector with a single ResNet-50 is available under a matching COCO-style protocol on DIOR-HBB, Table~\ref{tab:sota-dior} reports only our in-house 24-epoch baselines (Faster R-CNN and Cascade R-CNN) together with AlignDet, all evaluated on the same held-out validation split; this yields a complete single-to-multi-stage chain, Faster R-CNN $\to$ Cascade R-CNN $\to$ AlignDet, under one protocol, isolating the contribution of the cascade stages and of the high-precision alignment.

\begin{table}[pos=!htbp]
\centering
\footnotesize
\setlength{\tabcolsep}{3pt}
\caption{Comparison with representative object detectors on DIOR (COCO-style AP, AP$_{50}$, AP$_{75}$, \%, single-scale inference). Only methods reporting COCO-style AP$_{50}$ are included; \textemdash\ denotes metrics not reported. Split: Official = official 11,738-image DIOR test split; Other = a split other than the official test split; Val 4,692 = our held-out validation split. Different splits are not directly comparable; bold marks the best value per metric among our Val 4,692 split results, whereas rows with an Official, Other, or different-protocol split are reported for reference only and excluded from bolding.
$^{\ddagger}$: our 24-epoch re-implementation; $^{\sharp}$: evaluation split not reported as the official test split; $^{\S}$: defogging front-end; $^{\P}$: results as cited in YOLO-SPCI~\cite{wang2025yolo}, split not verifiable; $^{\star}$: KD framework, not a new architecture.}
\label{tab:sota-dior}
\resizebox{\linewidth}{!}{%
\rmfamily
\begin{tabular}{@{}llccccc@{}}
\toprule
\textbf{Method} & \textbf{Backbone} & \textbf{Split} & \textbf{AP} & \textbf{AP$_{50}$} & \textbf{AP$_{75}$} & \textbf{Ep.} \\
\midrule
\multicolumn{7}{@{}l@{}}{\textit{Two-stage detectors}} \\
DS2D2$^{\star}$ (IEEE TGRS'25)~\cite{gao2025ds2d2} & R-18-FPN & Official & 45.6 & 70.9 & 49.7 & 24 \\
Lurker (Remote Sens.'25)~\cite{xiang2025lurker} & R-50-FPN & Official & 43.9 & 71.8 & 46.6 & 12 \\
FCDet (Remote Sens.'25)~\cite{li2025fcdet} & R-50-FPN & Official & \textemdash & 73.9 & \textemdash & 12 \\
PCViT$^{\sharp}$ (IEEE TGRS'24)~\cite{li2024pcvit} & PCViT+FRPN & Other & \textemdash & 80.25 & \textemdash & 24 \\
\midrule
\multicolumn{7}{@{}l@{}}{\textit{One-stage detectors}} \\
LA-YOLOv5$^{\sharp}$ (Sensors'22)~\cite{wan2022lag} & YOLOv5 & Other & 58.4 & 80.2 & 63.1 & 200 \\
LA-YOLOv3$^{\sharp}$ (Sensors'22)~\cite{wan2022lag} & YOLOv3 & Other & 59.8 & 80.8 & 64.2 & 200 \\
HAE-Net$^{\S}$ (IEEE JSTARS'26)~\cite{liao2026haenet} & YOLO11s & Official & \textemdash & 76.2 & \textemdash & 320 \\
DCA-Net (Remote Sens.'26)~\cite{gao2026dcanet} & YOLOv8n & Official & \textemdash & 71.6 & \textemdash & 80 \\
\midrule
\multicolumn{7}{@{}l@{}}{\textit{Transformer-based detectors}} \\
Deformable DETR$^{\P}$ (ICLR'21)~\cite{zhu2020deformable} & R-50 & Other & \textemdash & 80.0 & \textemdash & 50 \\
DINO-SE-SD (Remote Sens.'24)~\cite{yang2024dino} & R-50 & Official & 52.3 & 75.3 & 56.2 & 18 \\
PSWP-DETR$^{\sharp}$ (IEEE TGRS'25)~\cite{zhong2025pswp} & R-50 & Other & 62.2 & 83.5 & 67.5 & 72 \\
\midrule
\multicolumn{7}{@{}l@{}}{\textit{Different protocol (not directly comparable)}} \\
PIR-SBFR (Sensors'26)~\cite{wang2026pir} & YOLOv11n & Diff.\ protocol & 65.5 & 84.9 & 70.7 & 200 \\
\midrule
\rowcolor{gray!20}
Faster R-CNN$^{\ddagger}$ (NeurIPS'15)~\cite{ren2015faster} & R-50-FPN & Val 4,692 & 50.3 & 77.0 & 54.6 & 24 \\
\rowcolor{gray!20}
Cascade R-CNN$^{\ddagger}$ (CVPR'18)~\cite{cai2018cascade} & R-50-FPN & Val 4,692 & 52.8 & 77.8 & 58.7 & 24 \\
\cdashline{1-7}
\rowcolor{gray!20}
\textbf{AlignDet (Ours)} & R-50 & Val 4,692 & \textbf{58.8} & \textbf{82.3} & \textbf{65.7} & 24 \\
\rowcolor{gray!20}
\multicolumn{3}{@{}l@{}}{\quad $\Delta$ vs.\ Cascade R-CNN$^{\ddagger}$} & (+6.0) & (+4.5) & (+7.0) & \textemdash \\
\bottomrule
\end{tabular}%
}
\end{table}

\subsubsection{Scale-wise Error Analysis}

To understand where the improvement originates, we examine the performance gain across object scales.
As shown in Table~\ref{tab:ablation_coco}, AlignDet improves AP$_S$ by $+2.0$ (22.7 to 24.7), AP$_M$ by $+5.1$ (41.9 to 47.0), and AP$_L$ by $+11.3$ (47.9 to 59.2) over the Cascade R-CNN baseline.
The most pronounced gain occurs for large objects, suggesting that a substantial portion of the baseline's performance deficit lies in large-target boundary regression: as objects occupy more pixels, even moderate imprecision in bounding box estimates is heavily penalized under strict IoU criteria.
Conversely, small objects exhibit relatively modest gains, which may indicate that the baseline already recovers their approximate positions and that further refinement is constrained by their inherently limited spatial resolution in the feature map.
This scale-dependent pattern is consistent with the error decomposition analysis presented below, which attributes the overall improvement primarily to reduced localization error.

\subsubsection{Error Decomposition}

To identify the source of the improvement, we further analyze localization accuracy on matched predictions.
Table~\ref{tab:loc-error} reports the mean per-parameter localization errors for AlignDet and the Cascade R-CNN baseline, where each ground-truth box is matched to the same-category prediction with the highest IoU (IoU $\ge 0.5$).
AlignDet consistently reduces the error across all four parameters, with relative reductions of 13.4\% in center $x$, 10.5\% in center $y$, 6.3\% in width, and 6.2\% in height.
These reductions indicate that the AP$_{75}$ gains observed in Fig.~\ref{fig:iou-gap} are driven primarily by more accurate bounding box regression.
Combined with the scale-wise analysis above, these results support the design rationale of APAN and CERHead---mitigating feature misalignment and coarse localization---and suggest that the performance improvement does not simply reflect increased model capacity.

\begin{table}[pos=!htbp]
\centering
\caption{Mean localization error on COCO val2017. Normalized center errors and relative size errors are reported; lower is better.}
\label{tab:loc-error}
\rmfamily
\footnotesize
\begin{tabular}{@{}l c c c@{}}
\toprule
Metric & Baseline & AlignDet & Reduction \\
\midrule
Center $x$ (norm.) & 0.0070 & 0.0060 & 13.4\% \\
Center $y$ (norm.) & 0.0082 & 0.0074 & 10.5\% \\
Width (rel.)       & 0.0958 & 0.0897 & 6.3\% \\
Height (rel.)      & 0.0861 & 0.0808 & 6.2\% \\
\bottomrule
\end{tabular}
\end{table}

\subsection{Mechanism Analysis of CERHead}

The performance gain of CERHead could stem from two sources: (i) increased capacity from adding parallel branches, or (ii) genuine scale-aware specialization. To distinguish them, we first inspect the routing behavior on COCO val2017, then compare dynamic routing against static alternatives under controlled conditions.

\subsubsection{Expert Specialization by Object Scale}

\begin{figure*}[pos=!t]
\centering
\begin{minipage}[c]{0.48\linewidth}
\centering
\includegraphics[width=\linewidth, keepaspectratio]{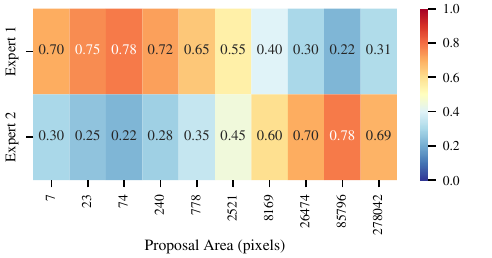}
\end{minipage}
\hfill
\begin{minipage}[c]{0.48\linewidth}
\centering
\includegraphics[width=\linewidth, keepaspectratio]{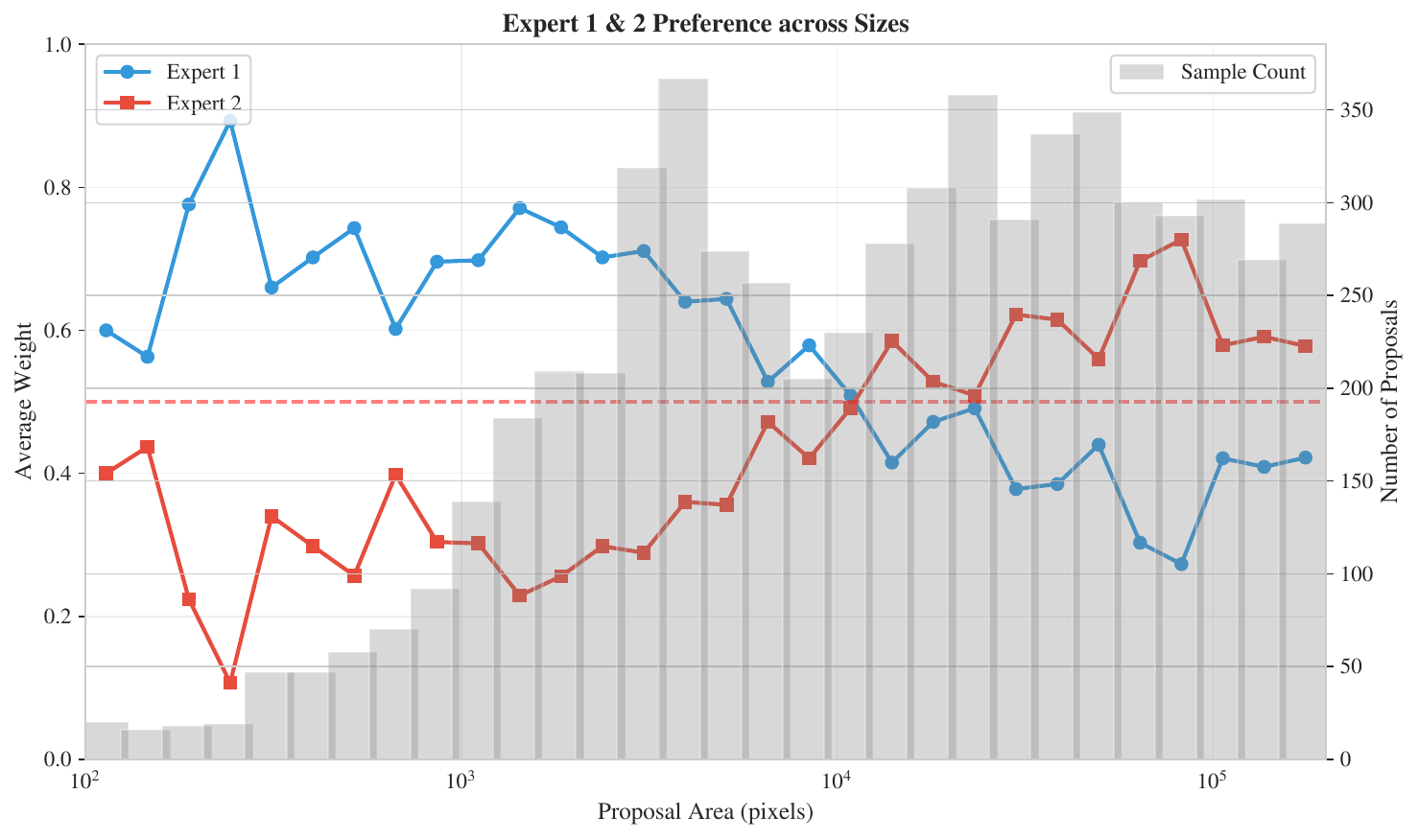}
\end{minipage}

\vspace{0.3em}

\noindent
\parbox{0.48\linewidth}{\centering\footnotesize\rmfamily (a) Expert selection frequency\label{fig:expert-freq}}%
\hfill
\parbox{0.48\linewidth}{\centering\footnotesize\rmfamily (b) Average routing weight\label{fig:expert-weight}}%

\caption{Expert specialization in CERHead on COCO val2017. (a) Selection frequency across proposal area bins: Expert~1 (top) is preferred for small proposals, while Expert~2 (bottom) dominates for large proposals. (b) Average routing weight versus proposal area; Expert~1 (blue) dominates small objects and Expert~2 (red) dominates large objects, with the transition aligning with the peak of the proposal distribution.}
\label{fig:expert-analysis}
\end{figure*}

Fig.~\ref{fig:expert-analysis} summarizes expert specialization: Fig.~\ref{fig:expert-freq} records the selection frequency of each expert across proposal area bins, and Fig.~\ref{fig:expert-weight} traces the average routing weight as a continuous function of proposal area.
The two visualizations consistently reveal a clear scale-dependent specialization pattern: Expert~1 is preferentially activated for proposals below $10^3$ pixels, Expert~2 dominates above $10^4$ pixels, and the transition occurs near $2.5\times10^3$--$10^4$ pixels.
Notably, the gray histogram in Fig.~\ref{fig:expert-weight} indicates that the majority of validation proposals fall within this transition region, suggesting that the learned specialization is actively exercised on the actual data distribution rather than remaining latent.
This strong scale preference provides preliminary evidence for the specialization hypothesis, but does not yet exclude the possibility that the gain arises simply from extra capacity.
We isolate these two factors in the following controlled comparison.

\subsubsection{Dynamic Routing vs.~Static Alternatives}

\begin{table}[pos=!htbp]
\centering
\caption{Dynamic routing vs.~static alternatives on COCO val2017. The Average Fusion baseline denotes a capacity-matched control that introduces a dual-branch equal-weight fusion in the third stage, and is therefore distinct from the standard Cascade R-CNN baseline without additional fusion reported in Table~\ref{tab:sota-coco}; the two are not directly comparable.}
\label{tab:dynamic-routing}
\rmfamily
\resizebox{\linewidth}{!}{%
\begin{tabular}{l c c c}
\toprule
Strategy & AP & AP$_{50}$ & AP$_{75}$ \\
\midrule
Fixed Expert 1 & 39.5 & 67.2 & 54.4 \\
Fixed Expert 2 & 37.4 & 65.2 & 51.9 \\
\midrule
\rowcolor{gray!20}
Average Fusion$^{\ddagger}$ (Baseline) & 38.6 & 66.1 & 52.8 \\
\cdashline{1-4}
\rowcolor{gray!20}
\textbf{Dynamic Routing (Ours)} & \textbf{42.1} & \textbf{68.3} & \textbf{56.4} \\
\rowcolor{gray!20}
& (+3.5) & (+2.2) & (+3.6) \\
\bottomrule
\end{tabular}
}

\vspace{2pt}
\footnotesize
\textit{Note: The Average Fusion control isolates the effect of routing from that of increased capacity: the slight increase from the standard Cascade R-CNN baseline (38.2 AP, Table~\ref{tab:sota-coco}) to this capacity-matched control (38.6 AP) is only 0.4 points and lies within single-run variability, whereas the further gain to dynamic routing (42.1 AP, $+3.5$ points at the same parameter count) is attributable to the routing mechanism itself.}
\end{table}
To disentangle whether the performance gain of CERHead stems from simply increased model capacity or genuine scale-aware specialization, we compare the proposed dynamic routing strategy against three static variants under the identical two-expert architecture, with results summarized in Table~\ref{tab:dynamic-routing}. Note that the capacity-matched control here differs from the standard Cascade R-CNN baseline in Table~\ref{tab:sota-coco}: the former additionally introduces a dual-branch equal-weight fusion in the third stage, and thus any gain over the 38.2 AP baseline reflects extra capacity rather than routing, which is precisely what the dynamic routing is compared against. The three static baselines are: (1) Fixed Expert 1, which activates only the first expert for all proposals; (2) Fixed Expert 2, which exclusively uses the second expert; and (3) Average Fusion, which aggregates outputs of both experts with equal weights as the capacity-matched reference.

Dynamic routing consistently outperforms all static counterparts across all evaluation metrics, achieving 42.1\% AP, 68.3\% AP$_{50}$, and 56.4\% AP$_{75}$. Compared with the Average Fusion baseline with the same parameter count, dynamic routing yields improvements of 3.5 points in AP, 2.2 points in AP$_{50}$, and 3.6 points in AP$_{75}$. The most prominent improvement appears under the strict AP$_{75}$ criterion, indicating that scale-conditioned expert selection is particularly effective for fine-grained bounding box refinement, and this benefit cannot be replicated by static feature combination alone.

Combined with the routing visualization in the previous section, these results indicate that the performance improvement does not merely come from increased parameters. The gating network learns to assign proposals of different scales to dedicated expert branches: Expert 1 specializes in small proposals demanding fine-grained localization, while Expert 2 handles large proposals requiring global context modeling. This instance-adaptive specialization is a key source of the high-IoU performance gain.

\subsection{Ablation Studies}

\subsubsection{Component-wise Ablation on COCO}

\begin{table*}[pos=!t]
\centering
\caption{Ablation results on COCO val2017.}
\resizebox{\textwidth}{!}{
\rmfamily
\begin{tabular}{lccccccccc}
\toprule
\multirow{2}{*}{ID} & \multicolumn{3}{c}{Modules} & \multirow{2}{*}{AP} & \multirow{2}{*}{AP$_{50}$} & \multirow{2}{*}{AP$_{75}$} & \multirow{2}{*}{AP$_S$} & \multirow{2}{*}{AP$_M$} & \multirow{2}{*}{AP$_L$} \\
\cmidrule(lr){2-4}
 & Baseline & APAN & CER & & & & & & \\
\midrule
1 & $\checkmark$ & $\times$ & $\times$ & 38.2 & 57.0 & 41.4 & 22.7 & 41.9 & 47.9 \\
2 & $\checkmark$ & $\checkmark$ & $\times$ & 40.4$^{\textcolor{green}{+2.2}}$ & 59.8$^{\textcolor{green}{+2.8}}$ & 44.8$^{\textcolor{green}{+3.4}}$ & 23.1$^{\textcolor{green}{+0.4}}$ & 43.5$^{\textcolor{green}{+1.6}}$ & 53.3$^{\textcolor{green}{+5.4}}$ \\
3 & $\checkmark$ & $\times$ & $\checkmark$ & 40.8$^{\textcolor{green}{+2.6}}$ & 60.5$^{\textcolor{green}{+3.5}}$ & 45.0$^{\textcolor{green}{+3.6}}$ & 22.9$^{\textcolor{green}{+0.2}}$ & 44.0$^{\textcolor{green}{+2.1}}$ & 55.9$^{\textcolor{green}{+8.0}}$ \\
4 & $\checkmark$ & $\checkmark$ & $\checkmark$ & 42.5$^{\textcolor{green}{+4.3}}$ & 61.6$^{\textcolor{green}{+4.6}}$ & 47.4$^{\textcolor{green}{+6.0}}$ & 23.1$^{\textcolor{green}{+0.4}}$ & 45.8$^{\textcolor{green}{+3.9}}$ & 58.2$^{\textcolor{green}{+10.3}}$ \\
5 & $\checkmark$ & $\checkmark$ & $\checkmark$ & \textbf{43.6}$^{\textcolor{green}{+5.4}}$ & \textbf{63.3}$^{\textcolor{green}{+6.3}}$ & \textbf{48.1}$^{\textcolor{green}{+6.7}}$ & \textbf{24.7}$^{\textcolor{green}{+2.0}}$ & \textbf{47.0}$^{\textcolor{green}{+5.1}}$ & \textbf{59.2}$^{\textcolor{green}{+11.3}}$ \\
\bottomrule
\end{tabular}
}
\label{tab:ablation_coco}
\par\smallskip
{\footnotesize\rmfamily \textit{Note: The full AlignDet further adopts a DCNv2-enhanced backbone as a standard component; the remaining gap between the $+\text{APAN}+\text{CER}$ configuration and the full model is attributed to this backbone enhancement rather than to a proposed module.}}
\end{table*}

Table~\ref{tab:ablation_coco} reports the contribution of each proposed module.
Starting from the Cascade R-CNN baseline (38.2\% AP), each module yields consistent improvements when added individually.
APAN contributes $+2.2$ AP with a pronounced $+5.4$ AP$_L$ gain, indicating its particular benefit for large-object detection where multi-scale feature alignment is most impactful.
CERHead brings a $+3.6$ AP$_{75}$ improvement, reflecting enhanced strict localization accuracy.
Since each configuration is trained once, we do not interpret sub-point margins as reliable effects; in particular, the small AP$_S$ changes among rows 2--3 ($\le 0.4$ points) are treated as inconclusive, and our conclusions rest on the larger AP, AP$_{75}$, and AP$_L$ differences.

When combined, APAN and CERHead together yield a $+4.3$ AP gain (ID~4).
The complete AlignDet (ID~5) achieves \textbf{43.6}\% AP, a $+5.4$ improvement over the baseline, with the largest relative gains concentrated in AP$_L$ ($+11.3$) and AP$_{75}$ ($+6.7$).
These results demonstrate that the two proposed modules address complementary aspects of the detection pipeline and can be effectively integrated.

\begin{figure*}[pos=!t]
  \centering
  \includegraphics[width=\textwidth]{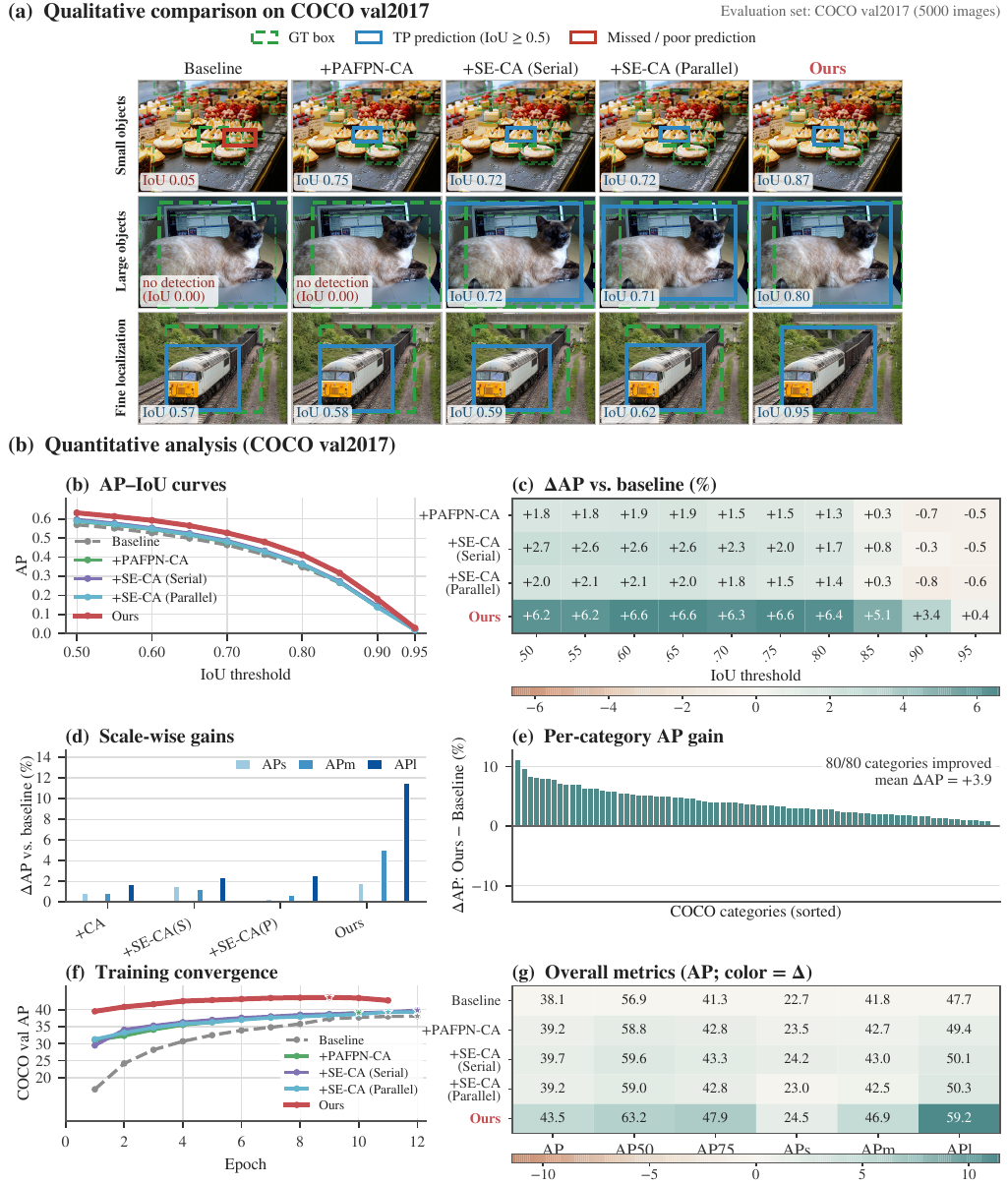}
  \caption{Qualitative and quantitative localization analysis along the progressive ablation path on COCO val2017, complementing Table~\ref{tab:ablation_coco}. (a) Qualitative examples for small objects (row 1), large objects (row 2), and fine localization (row 3) for Baseline, +PAFPN-CA, +SE-CA (Serial), +SE-CA (Parallel), and AlignDet (Ours); green dashed boxes denote ground truth, blue solid boxes denote true positives (IoU $\geq 0.5$), and red solid boxes denote low-IoU or missed predictions. (b) AP versus IoU threshold across 0.50--0.95; (c) per-threshold $\Delta$AP; (d) scale-wise AP gains; (e) per-category AP gain over all 80 COCO categories; (f) validation AP during the first 12 training epochs; (g) overall COCO metrics. All results are from the unified re-evaluation of the variant checkpoints on the 5000 COCO val2017 images.}
  \label{fig:ablation-prog}
\end{figure*}

\noindent\textbf{Progressive ablation and localization analysis.} Table~\ref{tab:ablation_coco} reports the comprehensive module ablation. To complement it with a focused view of localization behavior along a progressive variant path (Baseline, +PAFPN-CA, +SE-CA (Serial), +SE-CA (Parallel), and AlignDet), we examine the unified re-evaluation summarized in Fig.~\ref{fig:ablation-prog}. The new analysis extends the two-model AP--IoU comparison in Fig.~\ref{fig:iou-gap} by including the intermediate variants. The qualitative examples in Fig.~\ref{fig:ablation-prog}(a) illustrate improved alignment on small objects, occluded large objects, and tightly cropped regions. These examples are illustrative, while the quantitative panels provide the broader comparison.

Across IoU thresholds from 0.50 to 0.95, AlignDet outperforms the compared variants, with larger gains at stricter thresholds (Fig.~\ref{fig:ablation-prog}(b,c)), consistent with improved localization precision. The scale-wise results show gains over the baseline for small, medium, and large objects, with the largest increase for large objects (+11.5 AP$_L$), followed by medium (+5.1 AP$_M$) and small objects (+1.8 AP$_S$) (Fig.~\ref{fig:ablation-prog}(d)). AlignDet also improves AP in all 80 COCO categories, with a mean category-level gain of +3.9 AP (Fig.~\ref{fig:ablation-prog}(e)). The learning curves show higher validation AP for AlignDet than for the baseline and intermediate variants during the first 12 epochs (Fig.~\ref{fig:ablation-prog}(f)). In the unified re-evaluation, AlignDet reaches 43.5 AP, 63.2 AP$_{50}$, and 47.9 AP$_{75}$, versus 38.1, 56.9, and 41.3 for the baseline; the corresponding gains are +5.4, +6.3, and +6.6 points (Fig.~\ref{fig:ablation-prog}(g)). The AP$_S$, AP$_M$, and AP$_L$ gains are +1.8, +5.1, and +11.5 points, respectively. These results complement the full module ablation in Table~\ref{tab:ablation_coco} and indicate that the progressive variants improve detection performance, particularly at high IoU thresholds and for large objects. The unified re-evaluation AP values for the two shared entries, Baseline (38.1 versus 38.2) and AlignDet (43.5 versus 43.6), differ from Table~\ref{tab:ablation_coco} by 0.1 point each; this comparison applies only to these two entries.

\noindent\textbf{Statistical uncertainty of the paired differences.} To assess how much of these margins could be attributed to the finite evaluation set, we performed a paired image-level bootstrap over the 5,000 val2017 images ($B=1000$ resamples with replacement; the same resampled image set is shared by all models, and AP, AP$_{50}$, and AP$_{75}$ are recomputed following the COCO protocol). The per-model bootstrap standard deviations are 0.43--0.45 AP. The paired 95\% confidence intervals exclude zero for all comparisons of AlignDet or of an intermediate variant against the baseline: AlignDet improves over the baseline by $+5.39$ AP (95\% CI $[+4.91, +5.84]$), $+6.24$ AP$_{50}$ ($[+5.57, +6.82]$), and $+6.62$ AP$_{75}$ ($[+5.89, +7.31]$), and over the strongest intermediate variant (PAFPN-CA with serial CA--SE, 39.71 AP) by $+3.76$ AP ($[+3.28, +4.20]$) and $+4.62$ AP$_{75}$ ($[+3.91, +5.26]$); the corresponding two-sided bootstrap $p$-values attain the minimum attainable value $2/(B+1)\approx 0.002$. Each intermediate variant also exceeds the baseline by $+1.07$ to $+1.64$ AP with intervals excluding zero. We emphasize that these intervals quantify evaluation-set sampling variability only---because each model is trained once, they do not capture training-seed variance and are not a substitute for multi-seed training. Consequently, the small sub-point margins among the attention variants should still be interpreted with caution.

\subsubsection{Ablation on APAN Structures}

Table~\ref{tab:ablation_apfn_coco} compares multiple attention configurations embedded in the neck module.
Starting from the Cascade R-CNN baseline (38.2\% AP), adding PAFPN alone yields a modest gain to 38.8\% AP ($+0.6$), and incorporating either coordinate attention (CA) or squeeze-and-excitation (SE) individually further raises AP to 39.3\% and 39.5\% ($+1.1$ and $+1.3$ over the full baseline, i.e., $+0.5$ and $+0.7$ over the PAFPN-only row), indicating that both spatial and channel recalibration contribute positively to detection performance.
We further examine two serial orders: CA followed by SE (Serial-A) and SE followed by CA (Serial-B).
Both achieve similar accuracy (39.8\% vs.\ 40.0\% AP); the 0.2-point difference is within the run-to-run variation expected for single training runs, so we do not interpret it as evidence of a genuine ordering effect.
The parallel combination attains the highest AP in this table (40.4\%), 0.4 points above the best serial variant. As this margin is likewise comparable to single-run variability, we regard the parallel design as a reasonable default rather than claim a well-established advantage over serial stacking; the conclusions in this subsection rest on the larger gains over the PAFPN-only row (up to $+1.6$ AP and $+4.7$ AP$_L$) rather than on the small differences among attention variants.
The parameter and computation overhead of the parallel design is negligible compared with serial alternatives, as each attention branch introduces only a small fraction of the total model cost.

\begin{table*}[pos=!t]
\centering
\caption{Ablation results of APAN on COCO val2017.}
\resizebox{\textwidth}{!}{
\rmfamily
\begin{tabular}{lcccccccccc}
\toprule
\multirow{2}{*}{ID} & \multicolumn{3}{c}{Modules} & \multirow{2}{*}{Fusion} & \multirow{2}{*}{AP} & \multirow{2}{*}{AP$_{50}$} & \multirow{2}{*}{AP$_{75}$} & \multirow{2}{*}{AP$_S$} & \multirow{2}{*}{AP$_M$} & \multirow{2}{*}{AP$_L$} \\
\cmidrule(lr){2-4}
 & PAFPN & CA & SE & & & & & & & \\
\midrule
1 & $\times$ & $\times$ & $\times$ & - & 38.2 & 57.0 & 41.4 & 22.7 & 41.9 & 47.9 \\
2 & $\checkmark$ & $\times$ & $\times$ & - & 38.8$^{\textcolor{green}{+0.6}}$ & 57.8$^{\textcolor{green}{+0.8}}$ & 42.2$^{\textcolor{green}{+0.8}}$ & 23.1$^{\textcolor{green}{+0.4}}$ & 42.4$^{\textcolor{green}{+0.5}}$ & 48.6$^{\textcolor{green}{+0.7}}$ \\
3 & $\checkmark$ & $\checkmark$ & $\times$ & - & 39.3$^{\textcolor{green}{+1.1}}$ & 58.9$^{\textcolor{green}{+1.9}}$ & 42.7$^{\textcolor{green}{+1.3}}$ & 23.5$^{\textcolor{green}{+0.8}}$ & 42.5$^{\textcolor{green}{+0.6}}$ & 49.4$^{\textcolor{green}{+1.5}}$ \\
4 & $\checkmark$ & $\times$ & $\checkmark$ & - & 39.5$^{\textcolor{green}{+1.3}}$ & 59.1$^{\textcolor{green}{+2.1}}$ & 43.1$^{\textcolor{green}{+1.7}}$ & 23.1$^{\textcolor{green}{+0.4}}$ & 42.8$^{\textcolor{green}{+0.9}}$ & 49.8$^{\textcolor{green}{+1.9}}$ \\
5 & $\checkmark$ & $\checkmark$ & $\checkmark$ & Serial-A & 39.8$^{\textcolor{green}{+1.6}}$ & 59.4$^{\textcolor{green}{+2.4}}$ & 43.8$^{\textcolor{green}{+2.4}}$ & \textbf{23.6}$^{\textcolor{green}{+0.9}}$ & 43.1$^{\textcolor{green}{+1.2}}$ & 51.2$^{\textcolor{green}{+3.3}}$ \\
6 & $\checkmark$ & $\checkmark$ & $\checkmark$ & Serial-B & 40.0$^{\textcolor{green}{+1.8}}$ & 59.7$^{\textcolor{green}{+2.7}}$ & 44.1$^{\textcolor{green}{+2.7}}$ & 23.4$^{\textcolor{green}{+0.7}}$ & 42.9$^{\textcolor{green}{+1.0}}$ & 51.9$^{\textcolor{green}{+4.0}}$ \\
7 & $\checkmark$ & $\checkmark$ & $\checkmark$ & Parallel & \textbf{40.4}$^{\textcolor{green}{+2.2}}$ & \textbf{59.8}$^{\textcolor{green}{+2.8}}$ & \textbf{44.8}$^{\textcolor{green}{+3.4}}$ & 23.3$^{\textcolor{green}{+0.6}}$ & \textbf{43.5}$^{\textcolor{green}{+1.6}}$ & \textbf{53.3}$^{\textcolor{green}{+5.4}}$ \\
\bottomrule
\end{tabular}
}
\label{tab:ablation_apfn_coco}
\end{table*}

\subsubsection{Cross-dataset Ablation}

We further conduct identical component-wise ablations on PASCAL VOC and DIOR to examine generalization. Table~\ref{tab:ablation_cross} shows that the full model yields consistent improvements across both datasets. Notably, the relative contribution of individual modules varies with the data distribution, suggesting that APAN and CERHead address complementary bottlenecks whose importance shifts with the target domain. We elaborate on these dataset-specific patterns below.

\noindent\textbf{PASCAL VOC.} As shown in Table~\ref{tab:ablation_cross}(a), AlignDet improves AP by $+3.9$ over the baseline (52.2 to 56.1), with particularly notable gains in AP$_{75}$ ($+5.7$). The modular contributions follow a similar pattern to COCO: APAN provides the largest single-module gain (+2.6 AP), while CER contributes +1.5 AP.

\noindent\textbf{DIOR.} On the remote-sensing DIOR dataset (Table~\ref{tab:ablation_cross}(b)), the improvement is particularly pronounced: AP$_{75}$ increases by $+7.0$ and AP$_L$ by $+7.2$, confirming that the proposed modules are well-suited for remote sensing imagery where large objects dominate and precise localization is critical. Notably, CERHead achieves a +3.7 gain in AP$_{75}$ even without APAN, indicating that dynamic expert routing is particularly effective for the large-object-centric distribution of aerial imagery.

\begin{table*}[pos=!t]
\centering
\caption{Ablation results on PASCAL VOC 2007 and DIOR.}
\label{tab:ablation_cross}
\rmfamily\footnotesize
\setlength{\tabcolsep}{4pt}
\textit{(a) PASCAL VOC 2007}\par\vspace{2pt}
\begin{tabular}{@{}lcccccc@{}}
\toprule
\multirow{2}{*}{ID} & \multicolumn{3}{c}{Modules} & \multirow{2}{*}{AP} & \multirow{2}{*}{AP$_{50}$} & \multirow{2}{*}{AP$_{75}$} \\
\cmidrule(lr){2-4}
 & Baseline & APAN & CER & & & \\
\midrule
1 & $\checkmark$ & $\times$ & $\times$ & 52.2 & 78.5 & 57.1 \\
2 & $\checkmark$ & $\times$ & $\checkmark$ & 53.7$^{\textcolor{green}{+1.5}}$ & 78.9$^{\textcolor{green}{+0.4}}$ & 58.4$^{\textcolor{green}{+1.3}}$ \\
3 & $\checkmark$ & $\checkmark$ & $\times$ & 54.8$^{\textcolor{green}{+2.6}}$ & 80.6$^{\textcolor{green}{+2.1}}$ & 61.2$^{\textcolor{green}{+4.1}}$ \\
4 & $\checkmark$ & $\checkmark$ & $\checkmark$ & \textbf{56.1}$^{\textcolor{green}{+3.9}}$ & \textbf{81.2}$^{\textcolor{green}{+2.7}}$ & \textbf{62.8}$^{\textcolor{green}{+5.7}}$ \\
\bottomrule
\end{tabular}

\vspace{4pt}
\textit{(b) DIOR}\par\vspace{2pt}
\begin{tabular}{@{}lccccccccc@{}}
\toprule
\multirow{2}{*}{ID} & \multicolumn{3}{c}{Modules} & \multirow{2}{*}{AP} & \multirow{2}{*}{AP$_{50}$} & \multirow{2}{*}{AP$_{75}$} & \multirow{2}{*}{AP$_S$} & \multirow{2}{*}{AP$_M$} & \multirow{2}{*}{AP$_L$} \\
\cmidrule(lr){2-4}
 & Baseline & APAN & CER & & & & & & \\
\midrule
1 & $\checkmark$ & $\times$ & $\times$ & 52.7 & 77.8 & 58.7 & 19.0 & 44.6 & 66.2 \\
2 & $\checkmark$ & $\times$ & $\checkmark$ & 54.8$^{\textcolor{green}{+2.1}}$ & 78.6$^{\textcolor{green}{+0.8}}$ & 62.4$^{\textcolor{green}{+3.7}}$ & 19.3$^{\textcolor{green}{+0.3}}$ & 44.4$^{\textcolor{red}{-0.2}}$ & 69.6$^{\textcolor{green}{+3.4}}$ \\
3 & $\checkmark$ & $\checkmark$ & $\times$ & 56.6$^{\textcolor{green}{+3.9}}$ & 79.9$^{\textcolor{green}{+2.1}}$ & 63.2$^{\textcolor{green}{+4.5}}$ & 19.7$^{\textcolor{green}{+0.7}}$ & 45.2$^{\textcolor{green}{+0.6}}$ & 71.7$^{\textcolor{green}{+5.5}}$ \\
4 & $\checkmark$ & $\checkmark$ & $\checkmark$ & \textbf{58.8}$^{\textcolor{green}{+6.1}}$ & \textbf{82.3}$^{\textcolor{green}{+4.5}}$ & \textbf{65.7}$^{\textcolor{green}{+7.0}}$ & \textbf{22.1}$^{\textcolor{green}{+3.1}}$ & \textbf{50.8}$^{\textcolor{green}{+6.2}}$ & \textbf{73.4}$^{\textcolor{green}{+7.2}}$ \\
\bottomrule
\end{tabular}
\end{table*}

\subsection{Qualitative Visualization}

\begin{figure*}[pos=!t]
\centering
\begin{minipage}[t]{0.28\textwidth}
\centering
\includegraphics[width=\linewidth]{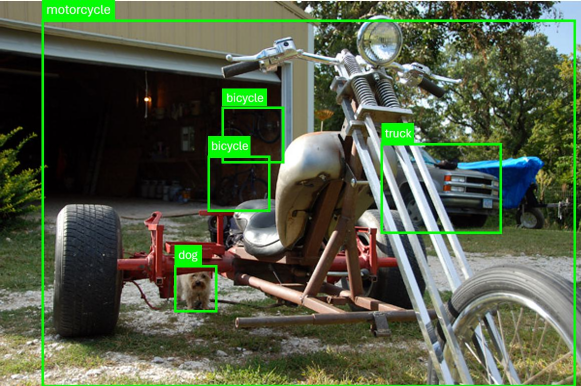}
\end{minipage}
\hfill
\begin{minipage}[t]{0.28\textwidth}
\centering
\includegraphics[width=\linewidth]{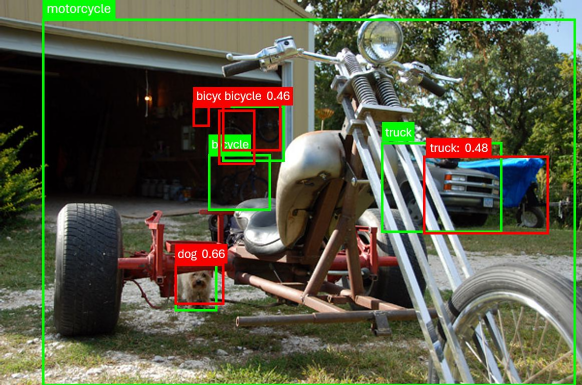}
\end{minipage}
\hfill
\begin{minipage}[t]{0.28\textwidth}
\centering
\includegraphics[width=\linewidth]{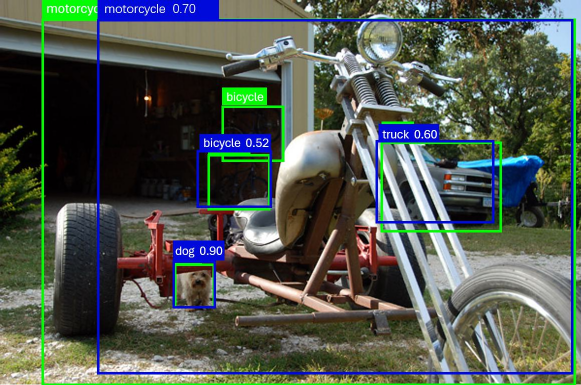}
\end{minipage}

\vspace{0.6em}

\begin{minipage}[t]{0.28\textwidth}
\centering
\includegraphics[width=\linewidth]{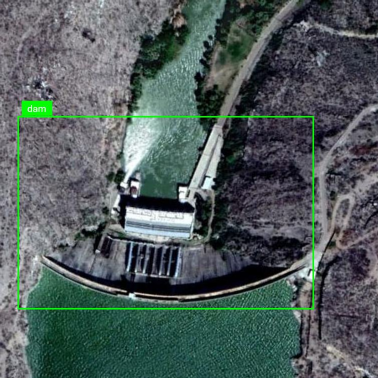}
\end{minipage}
\hfill
\begin{minipage}[t]{0.28\textwidth}
\centering
\includegraphics[width=\linewidth]{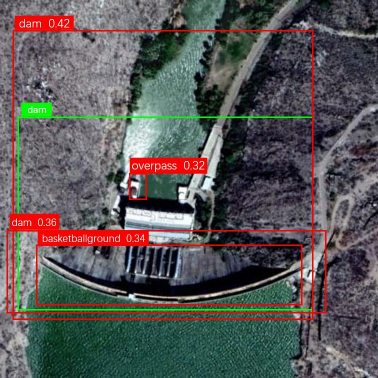}
\end{minipage}
\hfill
\begin{minipage}[t]{0.28\textwidth}
\centering
\includegraphics[width=\linewidth]{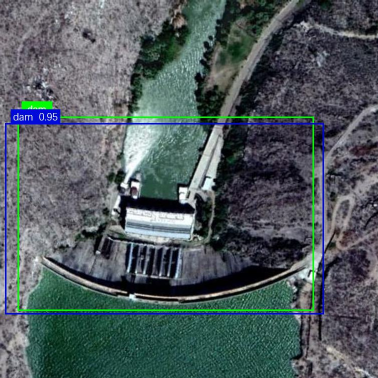}
\end{minipage}

\vspace{0.6em}

\begin{minipage}[t]{0.28\textwidth}
\centering
\includegraphics[width=\linewidth]{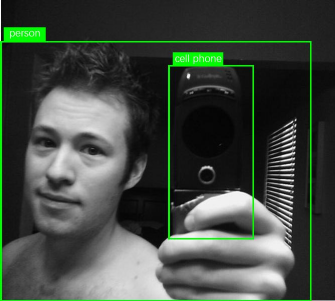}
\vspace{0.2em}
\centerline{\rmfamily\footnotesize (a)~Ground Truth}
\end{minipage}
\hfill
\begin{minipage}[t]{0.28\textwidth}
\centering
\includegraphics[width=\linewidth]{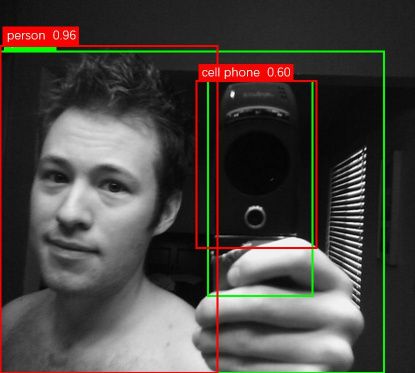}
\vspace{0.2em}
\centerline{\rmfamily\footnotesize (b)~Baseline}
\end{minipage}
\hfill
\begin{minipage}[t]{0.28\textwidth}
\centering
\includegraphics[width=\linewidth]{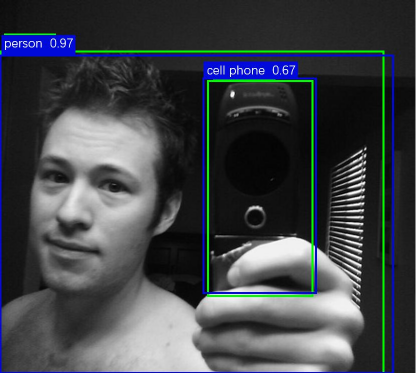}
\vspace{0.2em}
\centerline{\rmfamily\footnotesize (c)~Ours~(AlignDet)}
\end{minipage}

\caption{Qualitative comparison on COCO val2017 and DIOR. Each row shows a challenging detection scenario; green, red, and blue boxes denote ground truth, baseline predictions, and AlignDet predictions, respectively.}
\label{fig:qualitative}
\end{figure*}

To qualitatively illustrate the performance of AlignDet, we present representative results across three challenging scenarios in Fig.~\ref{fig:qualitative}. The examples are selected to cover diverse detection challenges---large natural objects, remote sensing targets, and compact objects requiring precise localization---and are representative of the overall trend observed in the validation set. In each row, we show the ground-truth annotation (green), baseline predictions (red), and AlignDet predictions (blue) for the same input image.

\noindent\textbf{Large-object recall in natural scenes.} The first row shows a scene containing a large motorcycle and several smaller objects. The baseline misses the motorcycle entirely and produces multiple low-confidence false positives for the smaller instances. AlignDet successfully detects the motorcycle and generates clean, high-confidence predictions for all objects, with bounding boxes closely aligned with the ground truth. This example illustrates the improved large-object recall consistent with the AP$_L$ gains reported in Table~\ref{tab:sota-coco}.

\noindent\textbf{False-positive suppression in remote sensing imagery.} The second row presents an aerial dam scene from the DIOR dataset. The baseline produces several false positives and misclassifies the dam. In contrast, AlignDet outputs a single high-confidence detection (score $= 0.95$) with tight spatial alignment to the ground truth, suppressing all spurious predictions. This qualitatively reflects the enhanced localization precision that underpins the AP$_{75}$ improvements observed in Table~\ref{tab:ablation_cross}.

\noindent\textbf{Precise localization on compact targets.} The third row shows a person interacting with a cellphone. While the baseline detects both targets, its bounding boxes are noticeably larger than the ground truth, particularly for the cellphone. AlignDet produces more compact and accurately aligned boxes for both instances, with the cellphone confidence improving from 0.60 to 0.67. This tighter localization illustrates the effect of CERHead in refining bounding box regression, consistent with the AP$_{75}$ gains quantified in the ablation studies (Table~\ref{tab:ablation_coco}).

Overall, these qualitative results are consistent with the quantitative improvements: AlignDet exhibits enhanced large-object recall, more precise bounding box localization, and reduced false-positive rates across diverse visual domains.

\section{Conclusion}
\label{sec:conclusion}

In this paper, we present AlignDet, a two-stage detector that improves high-precision localization through aligned multi-scale features and scale-adaptive regression. On MS COCO, AlignDet attains 43.6\% AP, 48.1\% AP$_{75}$, and 59.2\% AP$_L$ under the 12-epoch schedule, surpassing the Cascade R-CNN baseline by $+5.4$ AP and $+11.3$ AP$_L$, and it further reaches 80.5\% mAP on PASCAL VOC and 82.3\% AP$_{50}$ on DIOR. The gains concentrate at strict IoU thresholds and for large objects, and ablation, error-distribution, and qualitative analyses attribute them to scale-aware localization refinement rather than increased capacity, while the two complementary modules transfer across natural and aerial domains.

\subsection{Limitations and Future Work}

Despite the promising performance, AlignDet has several limitations. First, the MoE routing and parallel attention modules introduce non-negligible parameter and computation overhead (234G vs.\ 180G FLOPs), which restricts deployment on resource-constrained edge platforms; lightweight gating, pruning, and knowledge distillation are promising remedies. Second, as an axis-aligned detector built upon Cascade R-CNN, AlignDet may yield suboptimal bounding boxes for objects with extreme orientations, motivating extensions of APAN and CERHead to rotated detection frameworks. Third, all results are obtained from a single training run per configuration; although the paired image-level bootstrap analysis shows that the main gains exceed evaluation-set sampling variability, this test does not capture training-seed variability, so multi-seed training with repeated runs remains necessary to bound training randomness. Finally, broader evaluation under cross-domain and sensor shift is needed to establish robustness beyond the benchmarks considered here.

\appendix
\section{COCO-Style Full-Metric Results on DIOR}
\label{app:dior-full}

Table~\ref{tab:sota-dior-full} supplements Table~\ref{tab:sota-dior} by listing methods that report all three COCO-style metrics (AP, AP$_{50}$, and AP$_{75}$) together with our held-out test-split results (2,346 images, 70/20/10 re-split); literature rows retain their original splits as indicated in the Split column. Restricting the comparison to complete rows avoids empty entries and metric mixing, while the controlled module-wise comparison is given in Table~\ref{tab:ablation_cross}. On this independent test split, AlignDet improves over our re-implemented Cascade R-CNN on all three metrics (AP +2.00, AP$_{50}$ +0.85, AP$_{75}$ +3.10); the VOC-style mAP@0.5 shows the same trend (78.35\% vs.\ 77.59\%).

\begin{table}[t]
\centering
\footnotesize
\setlength{\tabcolsep}{4pt}
\caption{DIOR results under the COCO-style protocol (single-scale inference). Only methods reporting AP, AP$_{50}$, and AP$_{75}$ are included. Split: Official = official 11,738-image DIOR test split; Other = a split other than the official test split; Diff.\ protocol = different protocol; Test 2,346 = our held-out test split. Different splits are not directly comparable; bold marks the best value within each split group. $^{\ddagger}$Our re-implementation (24 epochs, $800\times800$); $^{\sharp}$: evaluation split not reported as the official test split; $^{\star}$DS2D2 reports COCO-style metrics for a ResNet-18 student distilled from a ResNet-101 teacher (arXiv:2512.04413).}
\label{tab:sota-dior-full}
\resizebox{\linewidth}{!}{%
\rmfamily
\begin{tabular}{@{}llccccc@{}}
\toprule
\textbf{Method} & \textbf{Backbone} & \textbf{Split} & \textbf{AP} & \textbf{AP$_{50}$} & \textbf{AP$_{75}$} & \textbf{Ep.} \\
\midrule
\multicolumn{7}{@{}l@{}}{\textit{Two-stage detectors}} \\
DS2D2$^{\star}$ (IEEE TGRS'25)~\cite{gao2025ds2d2} & ResNet-18-FPN & Official & 45.6 & 70.9 & 49.7 & 24 \\
Lurker (Remote Sens.'25)~\cite{xiang2025lurker} & ResNet-50-FPN & Official & 43.9 & 71.8 & 46.6 & 12 \\
\midrule
\multicolumn{7}{@{}l@{}}{\textit{One-stage detectors}} \\
LA-YOLOv5$^{\sharp}$ (Sensors'22)~\cite{wan2022lag} & YOLOv5 & Other & 58.4 & 80.2 & 63.1 & 200 \\
LA-YOLOv3$^{\sharp}$ (Sensors'22)~\cite{wan2022lag} & YOLOv3 & Other & 59.8 & 80.8 & 64.2 & 200 \\
PIR-SBFR (Sensors'26)~\cite{wang2026pir} & YOLOv11n & Diff.\ protocol & \textbf{65.5} & \textbf{84.9} & \textbf{70.7} & 200 \\
\midrule
\multicolumn{7}{@{}l@{}}{\textit{Transformer-based detectors}} \\
DINO-SE-SD (Remote Sens.'24)~\cite{yang2024dino} & ResNet-50 & Official & \textbf{52.3} & \textbf{75.3} & \textbf{56.2} & 18 \\
PSWP-DETR$^{\sharp}$ (IEEE TGRS'25)~\cite{zhong2025pswp} & ResNet-50 & Other & \textbf{62.2} & \textbf{83.5} & \textbf{67.5} & 72 \\
\midrule
\rowcolor{gray!20}
Cascade R-CNN$^{\ddagger}$ (CVPR'18)~\cite{cai2018cascade} & ResNet-50-FPN & Test 2,346 & 51.96 & 77.27 & 57.08 & 24 \\
\cdashline{1-7}
\rowcolor{gray!20}
\textbf{AlignDet (Ours)} & \textbf{R-50} & Test 2,346 & \textbf{53.96} & \textbf{78.12} & \textbf{60.17} & 24 \\
\rowcolor{gray!20}
& & & (+2.00) & (+0.85) & (+3.10) & \textemdash \\
\bottomrule
\end{tabular}%
}
\end{table}

\section*{Declaration of competing interest}
\addcontentsline{toc}{section}{Declaration of competing interest}
The authors declare that they have no known competing financial interests or personal relationships that could have appeared to influence the work reported in this paper.

\section*{Data availability}
\addcontentsline{toc}{section}{Data availability}
The datasets used in this study---MS COCO, PASCAL VOC, and DIOR---are publicly available. The source code supporting the findings of this study is available from the corresponding author upon reasonable request.

\bibliographystyle{elsarticle-num}
\bibliography{cas-refs}

\end{document}